\documentclass[twocolumn,letterpaper]{IEEEAerospaceCLS}  

\usepackage[]{graphicx}    
\usepackage[colorlinks=true, urlcolor=blue, linkcolor=black, citecolor=black]{hyperref} 
\newcommand{\ignore}[1]{}  
\usepackage{amsmath}
\usepackage{amsfonts}

\begin{document}
\title{Uncertainty-Aware 3D Reconstruction of Planetary Surfaces from Descent-Phase Imagery}

\author{%
Melonie de Almeida,
George Brydon,
Divya Persaud,
John Williamson,
Paul Henderson \\
University of Glasgow
}

\maketitle

\thispagestyle{plain}
\pagestyle{plain}

\begin{abstract}
Planetary digital elevation models (DEMs) support precision landing, hazard assessment, surface mobility, and scientific exploration. Descent imagery provides detailed terrain observations complementary to orbital stereo mapping. Wide-angle cameras increase terrain coverage during descent, but introduce strong lens distortion that, together with limited viewpoint diversity, weak parallax, and illumination-dependent appearance, complicates reconstruction. Conventional photogrammetric methods and existing machine learning (ML)-based approaches tailored to planetary surface reconstruction from descent imagery typically estimate a single surface without quantifying uncertainty. We introduce a variational Bayesian framework that jointly reconstructs terrain elevation and albedo from descent imagery while estimating their uncertainty. Evaluation on simulated lunar and Martian descent sequences compares reconstruction accuracy against the conventional Multi-View Stereo (MVS) baseline Metashape and the ML-based baselines Nerfacto and NePF, while assessing uncertainty quality. The proposed method retains broadly comparable reconstruction accuracy while additionally providing spatially varying elevation uncertainty estimates. Spatial coupling improves preservation of local terrain morphology, and the proposed reconstruction achieves lower relative elevation errors than the two ML-based baselines. The framework produces terrain maps that show both the reconstructed topography and confidence in that reconstruction, supporting scientific analysis, interpretation of archival data, and future mission planning. Project page: \url{https://meloniedealmeida.github.io/prob_3d_planets/}
\end{abstract}

\tableofcontents

\section{Introduction}
\label{sec:introduction}
Accurate 3D reconstruction of planetary surfaces is important for landing-site assessment~\cite{fergason2017slopes}, terrain-relative navigation~\cite{9843350}, rover mobility,~\cite{7500597} mission planning, and scientific interpretation. Digital Elevation Models (DEMs) provide a compact representation of surface topography, enabling analysis of slopes, craters, drainage structures, and other terrain features that influence mission safety or scientific value~\cite{Hynek2010}.

Planetary DEMs are commonly generated from orbital stereo imagery, complemented by laser altimetry, photoclinometry, or combinations of these techniques~\cite{planetary_stereo_dem,lunar_dem,mars_dem}. Orbital photogrammetry enables large-scale mapping and has played a central role in the exploration and analysis of the Moon~\cite{Scholten2012GLD100} and Mars~\cite{mcewen2024hirise,gwinner2016hrsc}. However, the resolution and coverage of these products depend on sensor capabilities, observation altitude, and acquisition geometry, and may be insufficient to resolve fine geological structures. Suitable orbital observations may also be unavailable for resource-constrained missions or newly explored targets.

Images captured during entry, descent, and landing (EDL) provide increasingly detailed surface observations, bridging the resolution gap between regional orbital DEMs and local measurements obtained after landing~\cite{soderblom2007topography,brydon2023planetary}. These images can be captured from small, low-cost platforms (such as hard landers) in order to facilitate imaging at new locations.  Archival descent imagery can also yield new topographic products without additional sensors. For example, images acquired during the Huygens probe's 2005 descent to Titan revealed branching drainage networks and fluvial channels, with stereo-derived terrain models supporting their interpretation as evidence of methane-driven erosion~\cite{tomasko2005huygens,soderblom2007topography}. More than a decade later, reprocessing these observations produced a revised terrain model of the landing site and its fluvial valleys~\cite{daudon2020huygens}, demonstrating their continuing scientific value.

Reconstructing terrain from descent imagery is a challenging inverse problem in which multiple surface configurations may be consistent with the observations. Predominantly nadir-facing cameras and limited lateral motion provide weak parallax, leaving elevation poorly constrained, particularly in peripheral or sparsely observed regions. Large altitude changes introduce substantial variations in scale and ground sampling distance. Wide-angle or fisheye cameras, which provide benefit in the form of extensive coverage and robustness to unstable altitude, complicate correspondence estimation when their distortion is not accurately modelled~\cite{nepf}. Motion blur, exposure variation, image noise, and incomplete coverage may further weaken the geometric evidence. Photometric ambiguity also arises because observed brightness depends jointly on albedo, surface orientation, and illumination and viewing geometry~\cite{hapke1981bidirectional}, allowing different combinations of elevation and appearance to give rise to similar images.

In this work, we introduce a probabilistic terrain representation that jointly models elevation and albedo from planetary descent imagery. Rather than recovering a single surface, we infer a distribution over complete terrain realizations, capturing both local elevation uncertainty and dependencies within the reconstructed terrain. The framework provides a DEM together with spatially varying uncertainty, allowing surface features to be assessed alongside their observational support. It targets offline processing of completed descent sequences, supporting post-mission scientific interpretation and the preparation of refined terrain maps for future mission planning.

The need for such uncertainty estimates arises partly
from the limitations of existing reconstruction methods.
Classical Structure-from-Motion (SfM)~\cite{ullman1979interpretation}
and Multi-View Stereo (MVS)~\cite{seitz2006comparison}
pipelines, including MicMac~\cite{rupnik2017micmac}
and Agisoft Metashape~\cite{AgisoftMetashape}, recover
camera geometry and dense surfaces from corresponding
image features. Their performance can degrade under
the weak parallax, scale variation, and challenging
imaging geometry of descent sequences, producing
incomplete or distorted terrain models~\cite{nepf}.
Although matching scores and residuals can indicate
reconstruction quality, their standard outputs provide
a single surface without directly describing the range
of elevations compatible with the observations.

Methods based on neural networks have also been applied to planetary surface reconstruction.
Neural Planetary Fields (NePF)~\cite{nepf} combines
a height-field representation with planetary reflectance modelling to improve reconstruction coverage from wide-angle descent imagery. However, like
standard Neural Radiance Fields
(NeRFs)~\cite{Mildenhall2020-hc} and
3D Gaussian Splatting~\cite{gaussian_splatting},
NePF produces a single scene estimate. However, its explicit elevations and physical relationship between terrain and image appearance provide a useful starting point for incorporating probabilistic modeling. Uncertainty-aware methods such as
ProbNeRF~\cite{probnerf}, Bayes' Rays~\cite{bayesrays}, and Horseshoe Splatting~\cite{horseshoe_splatting}
use other scene representations, requiring additional
surface extraction and uncertainty propagation to
obtain elevation uncertainty at fixed DEM coordinates.

We represent the terrain using a regular two-dimensional grid containing elevation and scalar albedo. The single-valued surface assumption provides a geometric prior suited to planetary terrain and a direct correspondence with the desired DEM~\cite{nepf}. Given the images and camera intrinsics and poses, which are treated as known, variational inference~\cite{blei2017variational} estimates a distribution over terrain configurations by comparing rendered predictions with the observations. Hapke reflectance~\cite{hapke1981bidirectional,Sato2014Hapke} accounts for illumination- and viewing-dependent brightness, allowing geometric priors and photometric evidence to constrain elevation and appearance jointly.

We compare a deterministic reference with four probabilistic approximations of the terrain elevation and albedo posterior. The \emph{Mean-field Gaussian approximation} assigns an independent Gaussian distribution to each quantity (elevation and albedo) at each grid cell, describing uncertainty through their mean and variance~\cite{blei2017variational}. The remaining models use normalizing flows to represent more flexible, non-Gaussian uncertainty~\cite{rezende2015normalizing,durkan2019spline}. The \emph{Mean-field Spline Flow} retains the mean-field assumption while relaxing the Gaussian distributional form. The \emph{Height-conditioned Albedo Spline Flow} additionally captures dependencies between elevation and albedo, while \emph{Spatially-coupled Height Spline Flow} also captures long-distance dependencies between elevations of different points on the surface. This lets us distinguish the benefits of flexible local uncertainty from those of modelling relationships within the terrain.

We evaluate the framework on simulated lunar and Martian descent sequences generated from high-fidelity terrain data. Reference geometry enables assessment of both elevation error and the calibration and informativeness of predicted uncertainty. Reconstruction accuracy is compared with established photogrammetric and deterministic neural methods.

\begin{figure*}[t]
    \centering
    \includegraphics[width=0.18\textwidth,height=0.18\textwidth]{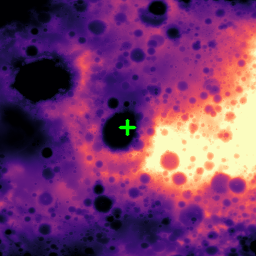}
    \hfill
    \includegraphics[width=0.18\textwidth,height=0.18\textwidth]{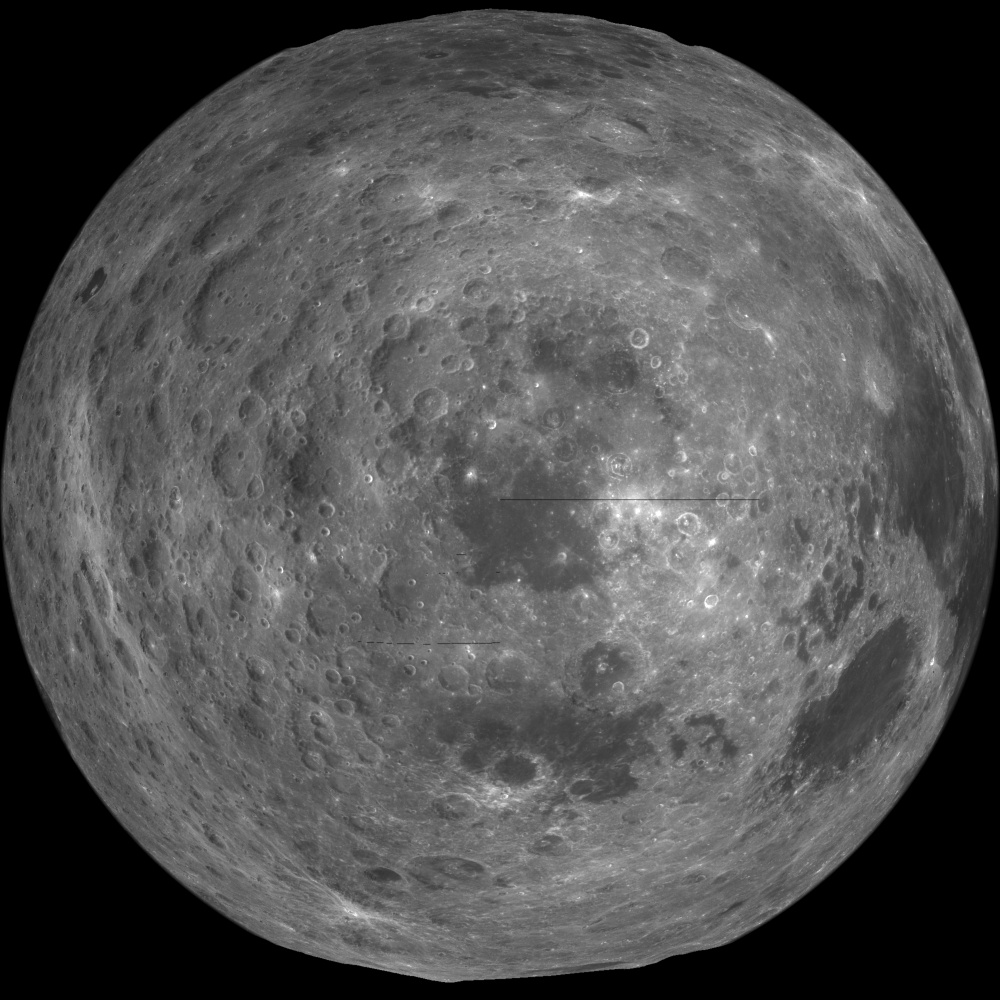}
    \hfill
    \includegraphics[width=0.18\textwidth,height=0.18\textwidth]{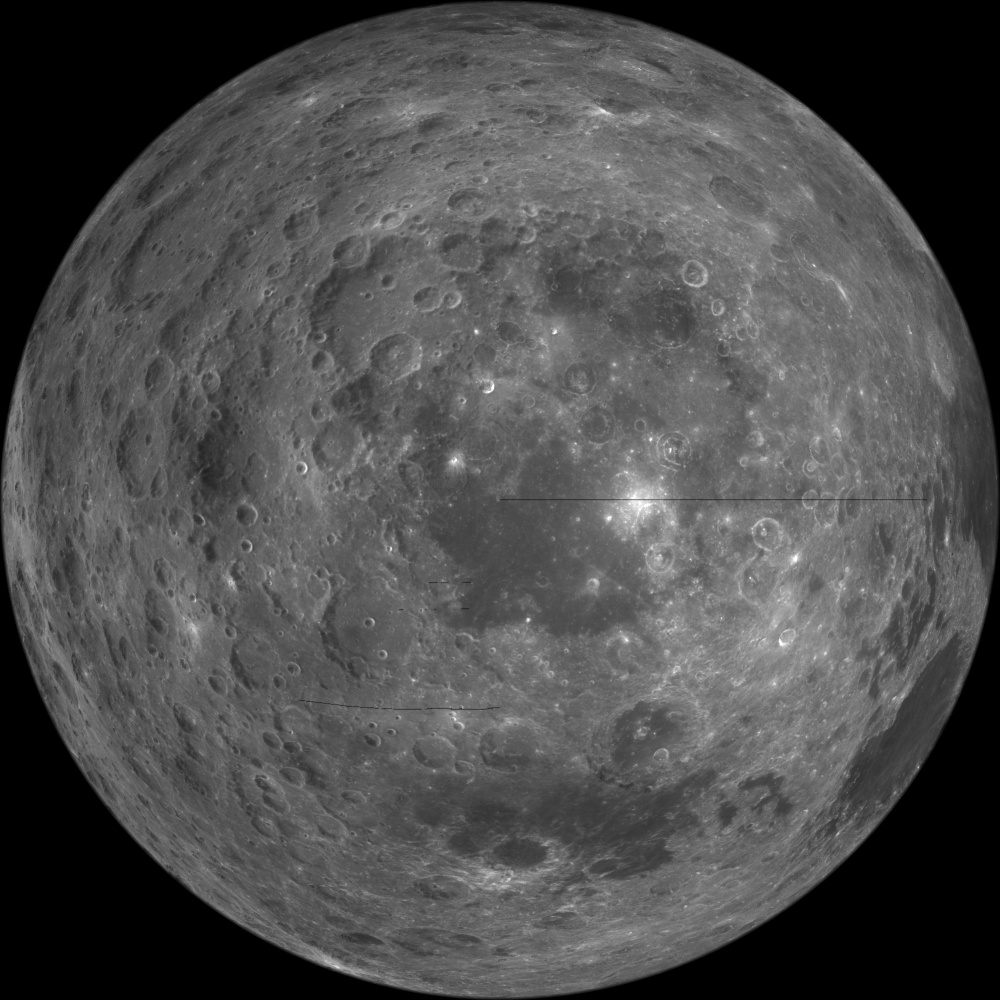}
    \hfill
    \includegraphics[width=0.18\textwidth,height=0.18\textwidth]{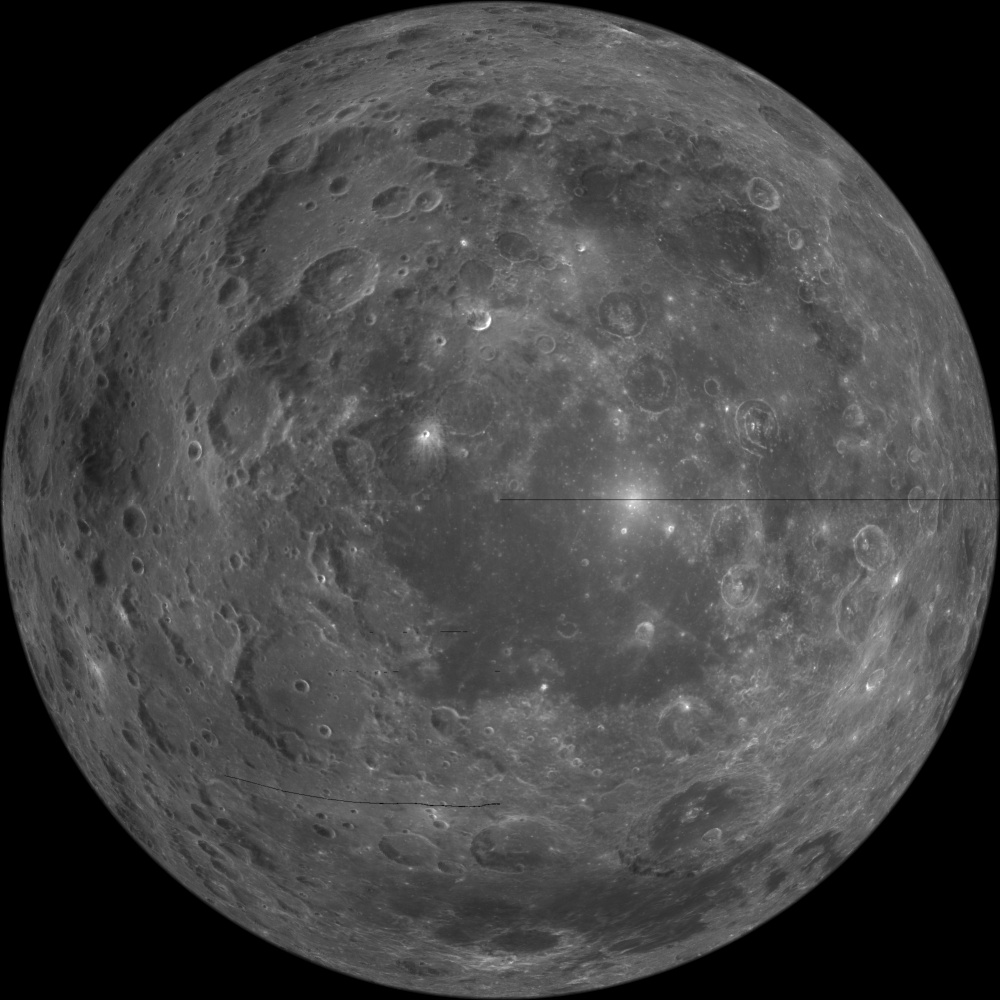}
    \hfill
    \includegraphics[width=0.18\textwidth,height=0.18\textwidth]{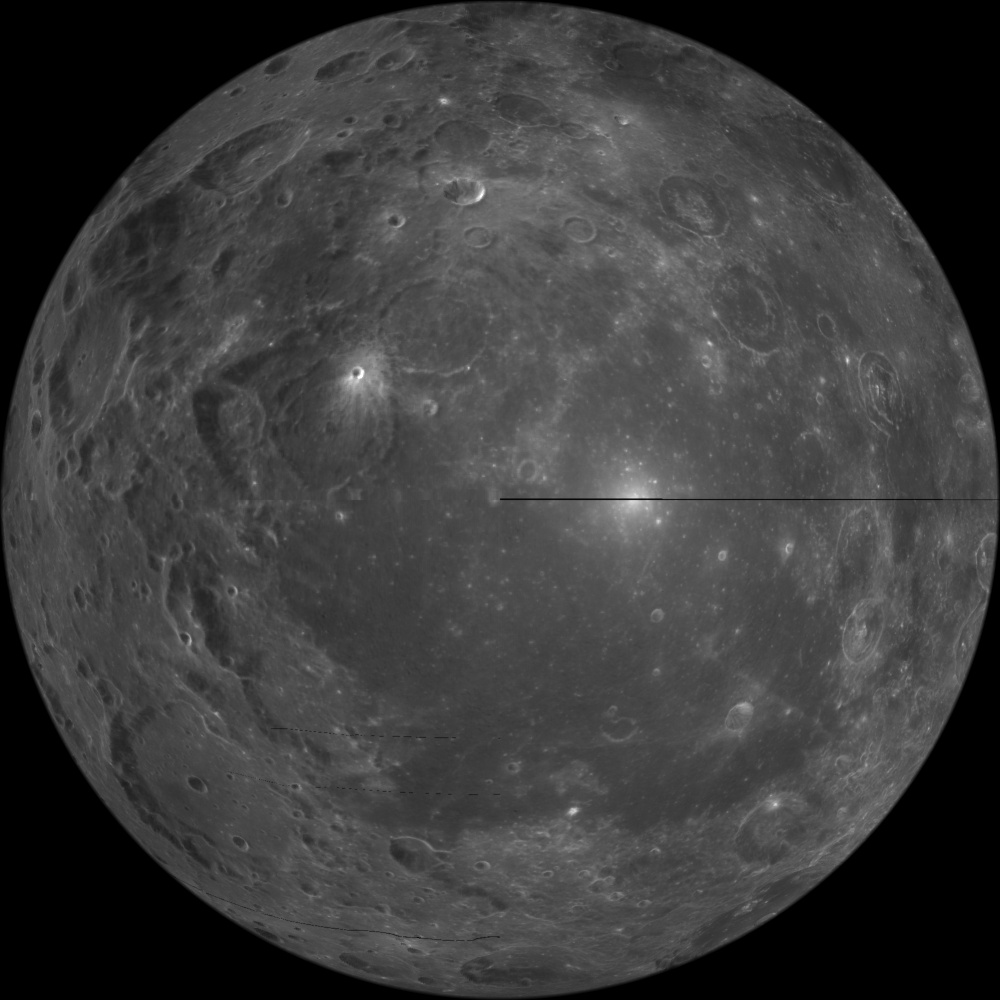}
    \caption{
    \textbf{First:} Height map and x-y camera center (green cross) for the lunar scene. \textbf{Remaining:} Example simulated descent views toward the center of the lunar scene, including the top-most and bottom-most views}
    \label{fig:lunar_data}
\end{figure*} 

\begin{figure*}[t]
    \centering
    \includegraphics[width=0.18\textwidth,height=0.18\textwidth]{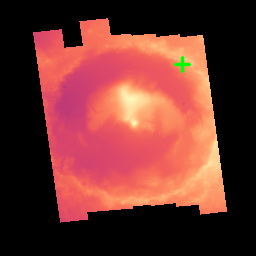}
    \hfill
    \includegraphics[width=0.18\textwidth,height=0.18\textwidth]{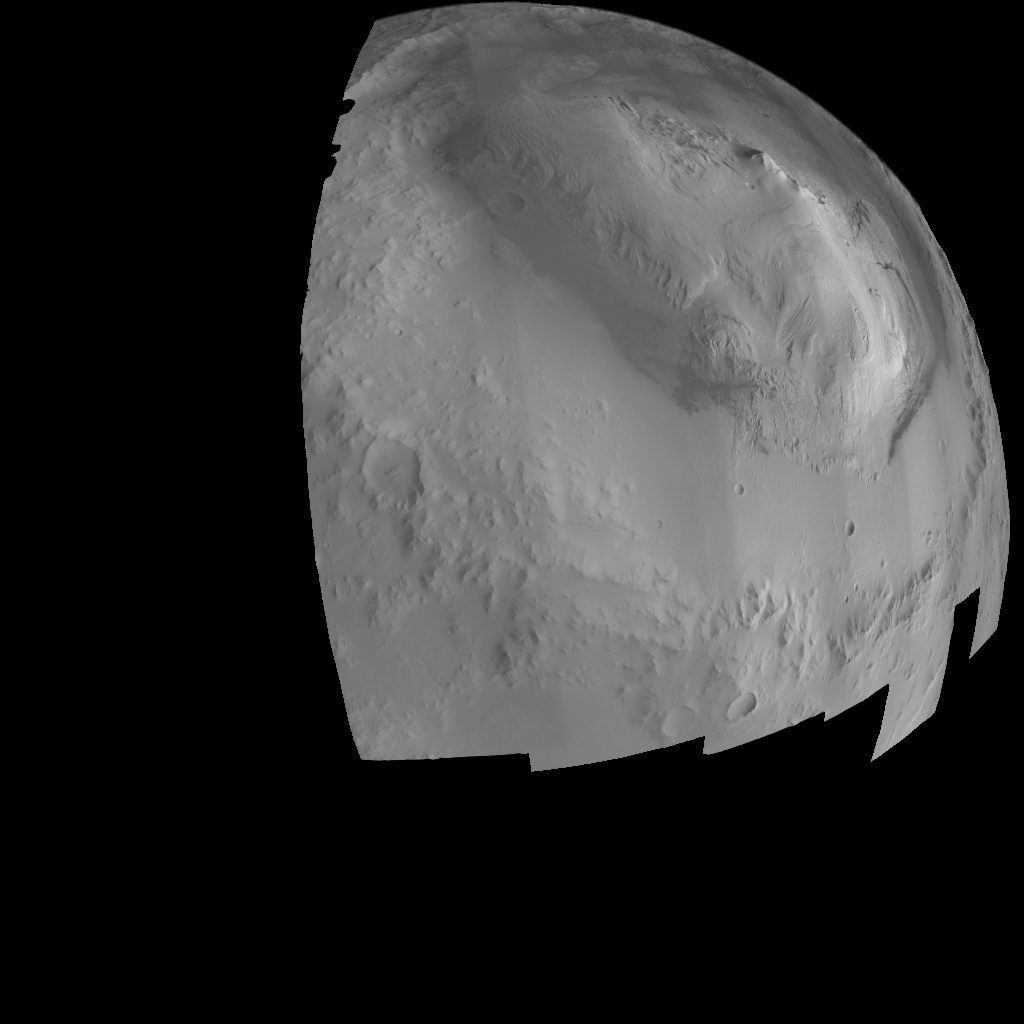}
    \hfill
    \includegraphics[width=0.18\textwidth,height=0.18\textwidth]{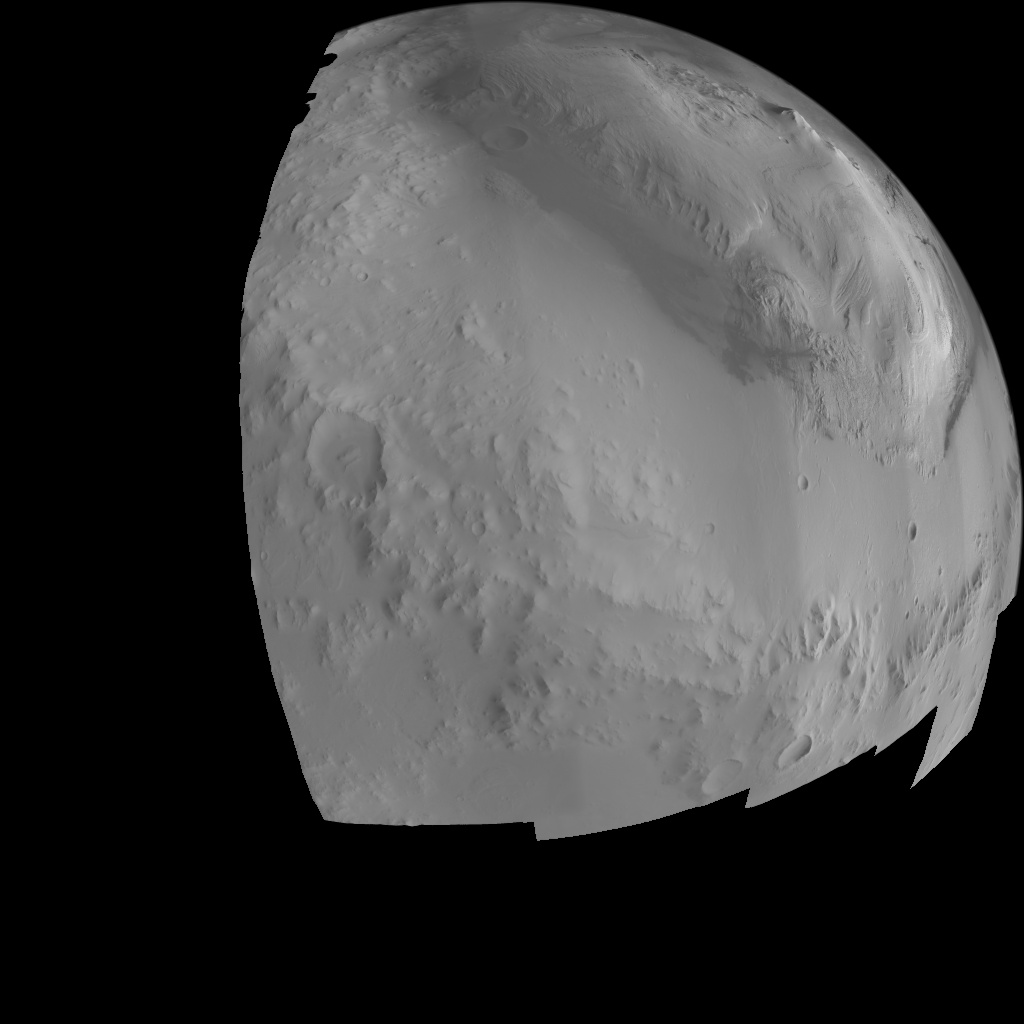}
    \hfill
    \includegraphics[width=0.18\textwidth,height=0.18\textwidth]{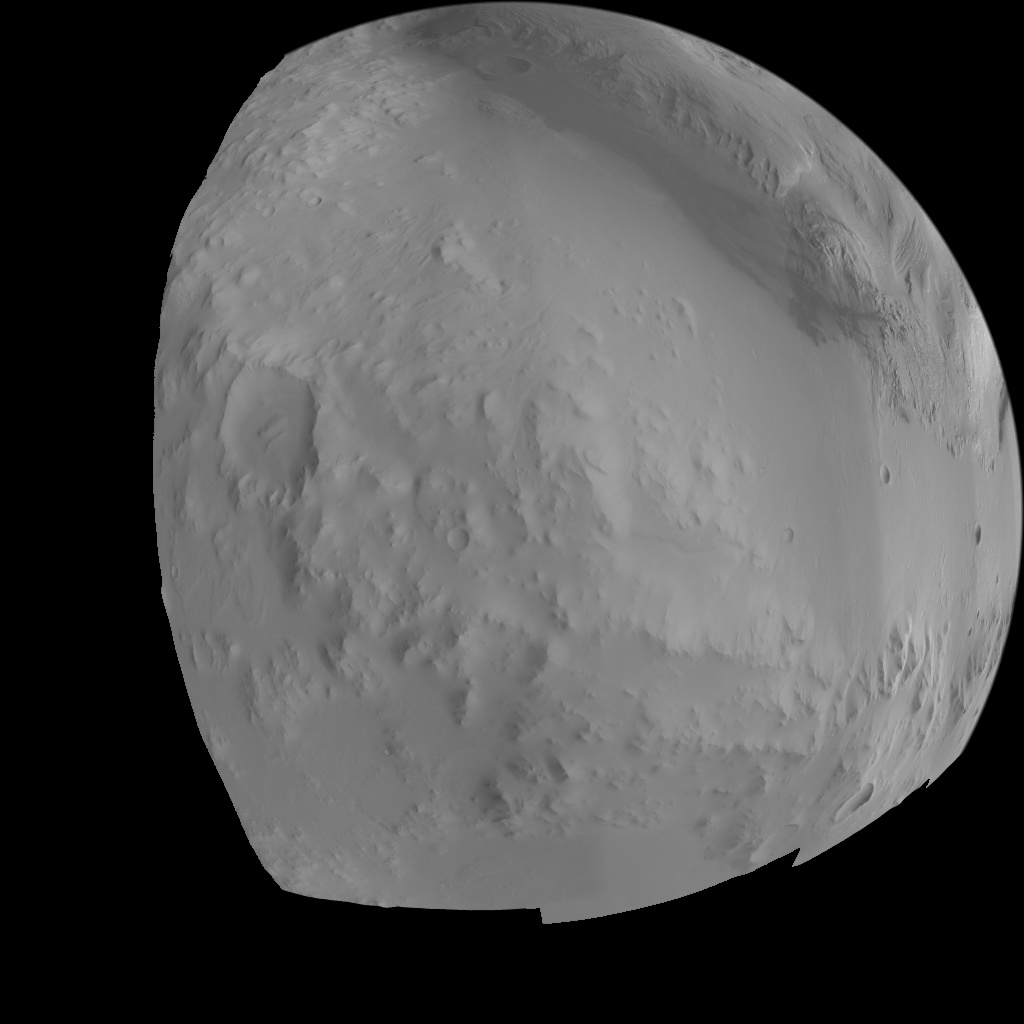}
    \hfill
    \includegraphics[width=0.18\textwidth,height=0.18\textwidth]{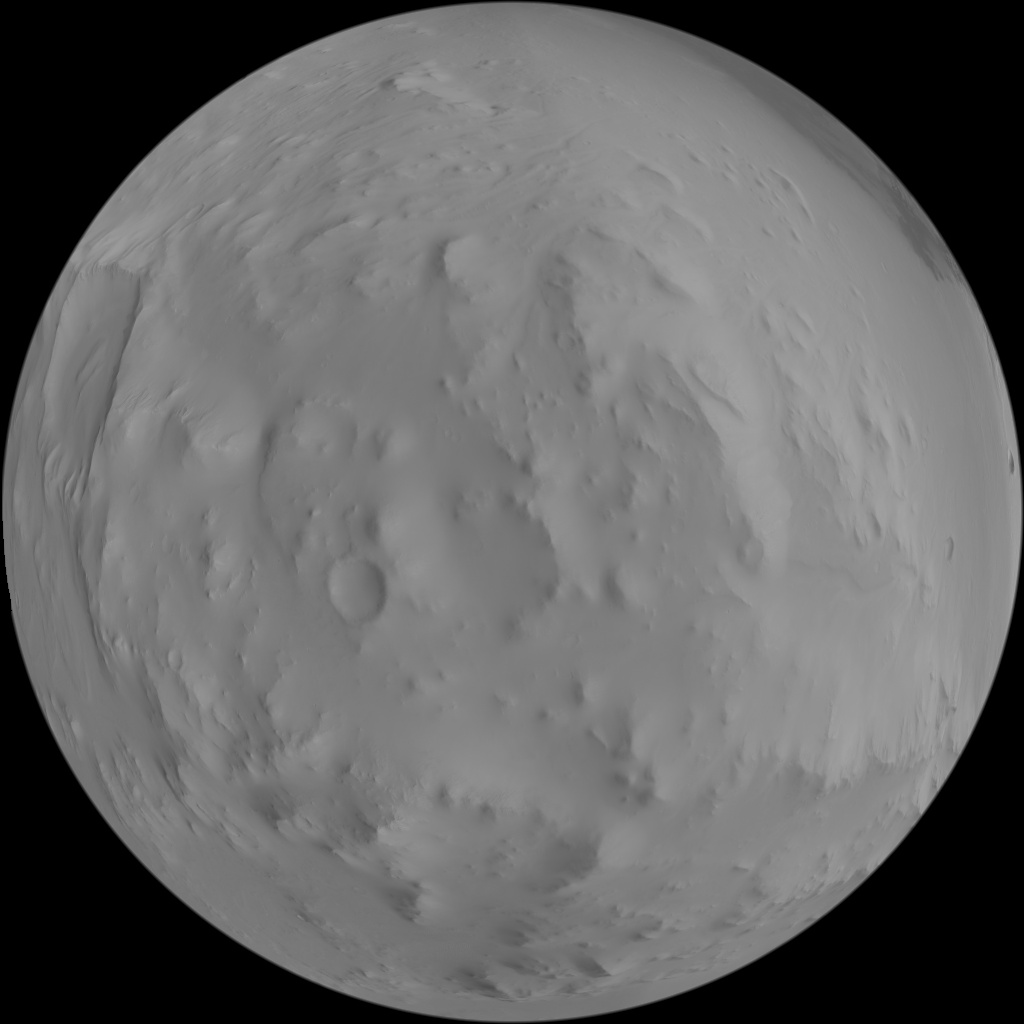}
    \caption{
    \textbf{First:}Height map and x-y camera center (green cross) for the Mars scene. \textbf{Remaining:} Example simulated descent views toward the top-right corner, including the top-most and bottom-most views}
    \label{fig:mars_data}
\end{figure*}

\section{Overview and Problem Formulation}
\label{sec:method_overview}

Our method reconstructs planetary surface geometry from a scalar albedo fisheye descent-image sequence, with known camera parameters. 
%
Let the input descent sequence be
\begin{equation}
    \mathcal{D}
    =
    \{(I_n,M_n,\Pi_n)\}_{n=1}^{K},
    \label{eq:input_data}
\end{equation}
where $I_n$ is the $n$\textsuperscript{th} image, $M_n$ is its valid-pixel mask, and $\Pi_n$ contains the known camera pose, intrinsics, distortion model, and scene-coordinate transformation. The fisheye images are used with distortion. Valid-pixel masks exclude the black regions outside the image area captured by the fisheye camera. 
When illumination-dependent reflectance is modelled, the illumination direction is assumed known from the simulation or mission geometry. 

We represent the planetary surface using a 2D grid $Z$ containing normalized heights and albedos:
\begin{equation}
    Z=(H,C)\in[-1,1]^{2N},
    \qquad N=R^2,
    \label{eq:latent_surface}
\end{equation}
where $H\in[-1,1]^N$ is the normalized height grid, $C\in[-1,1]^N$ is the corresponding normalized albedo grid, and $R$ is the grid resolution.
A fixed coordinate warp allocates more grid cells per unit surface area near the
landing region, where image pixels correspond to
more closely spaced surface locations. This gives
the terrain representation finer spatial resolution
where the imagery resolves finer surface detail.
The predicted image for camera $n$ from a sampled
terrain is given by
\begin{equation}
    \widehat{I}_n
    =
    \mathcal{R}(Z;\Pi_n,\mathbf{s}_n),
    \label{eq:rendering_operator}
\end{equation}
where $\mathbf{s}_n$ denotes the illumination direction at the time that the image was taken/simulated.

The representation above describes a single surface, much like a mesh or a photogrammetric point cloud. However, the descent images may not uniquely determine that surface. For example, in a weakly textured region under uniform illumination, different topography may look near-identical when imaged, while terrain obscured by a crater rim or ridge may be unobserved later in the descent. We therefore seek to represent a range of plausible DEMs whose rendered views agree with the captured images. A principled way to describe this uncertainty is through the posterior distribution $p(Z\mid\mathcal{D})$, which assigns relative likelihood to terrain configurations given the observations $\mathcal{D}$ and weak prior assumptions about the surface.

Computing this posterior exactly is impractical because it requires considering the enormous number of possible combinations of elevations and albedo values across the grid. We therefore use variational inference~\cite{blei2017variational} to approximate it with a tractable distribution $q_\theta(Z)$. Its parameters $\theta$ are optimized so that sampled terrains reproduce the observed images while remaining consistent with the prior assumptions. The resulting distribution provides both plausible terrain samples and spatially varying uncertainty in the reconstructed elevations.

\section{Representing Surface Topography}

\begin{figure*}[t]
    \centering
    \includegraphics[width=\textwidth]{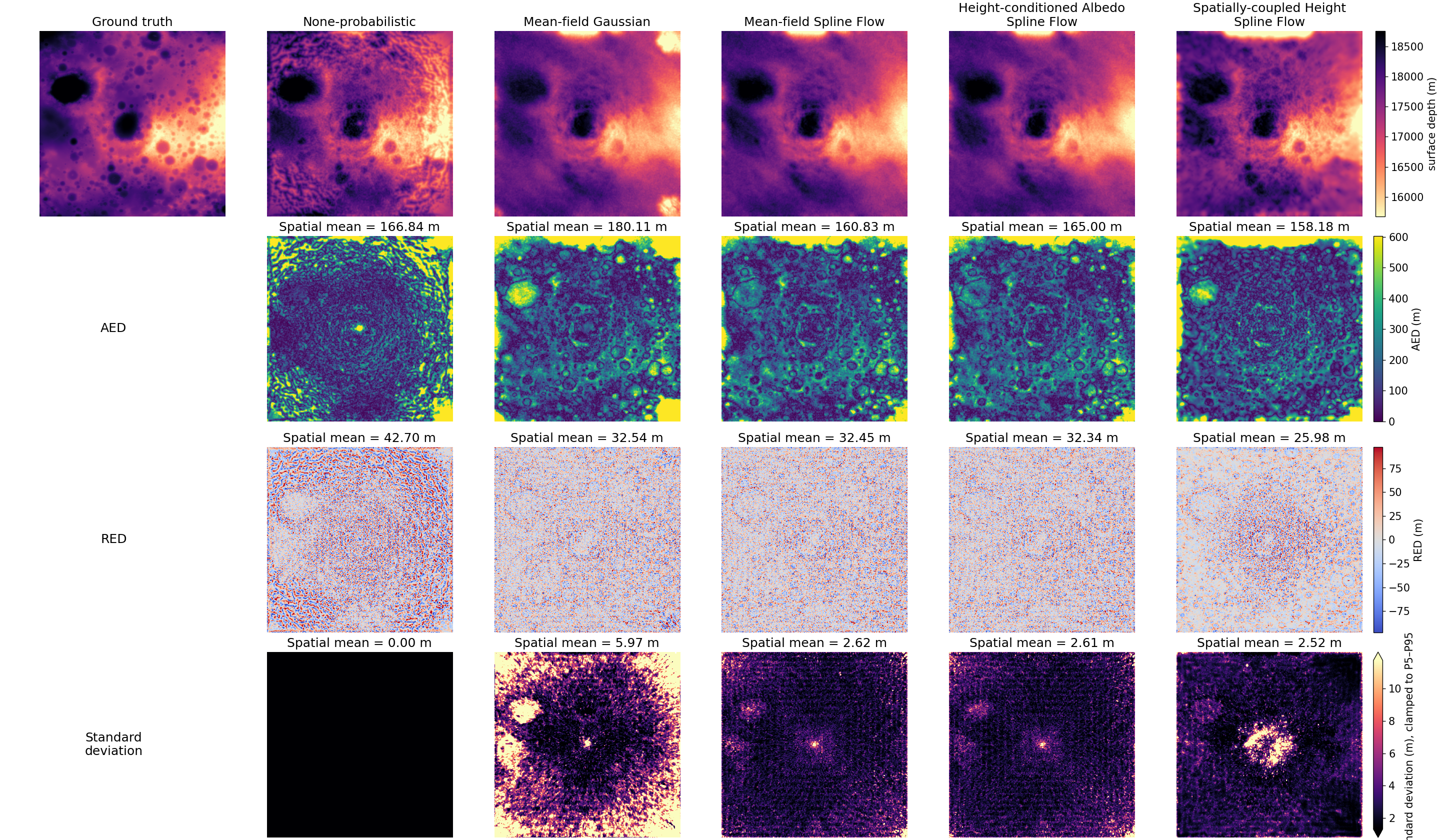}
    \caption{Comparison of reconstructed elevation profiles for the deterministic reference and four probabilistic variants.}
    \label{fig:five_variant_heightmap_comparison}
\end{figure*}

\label{sec:method_comparison}
\begin{figure}[t]
    \centering
    \includegraphics[width=\columnwidth]{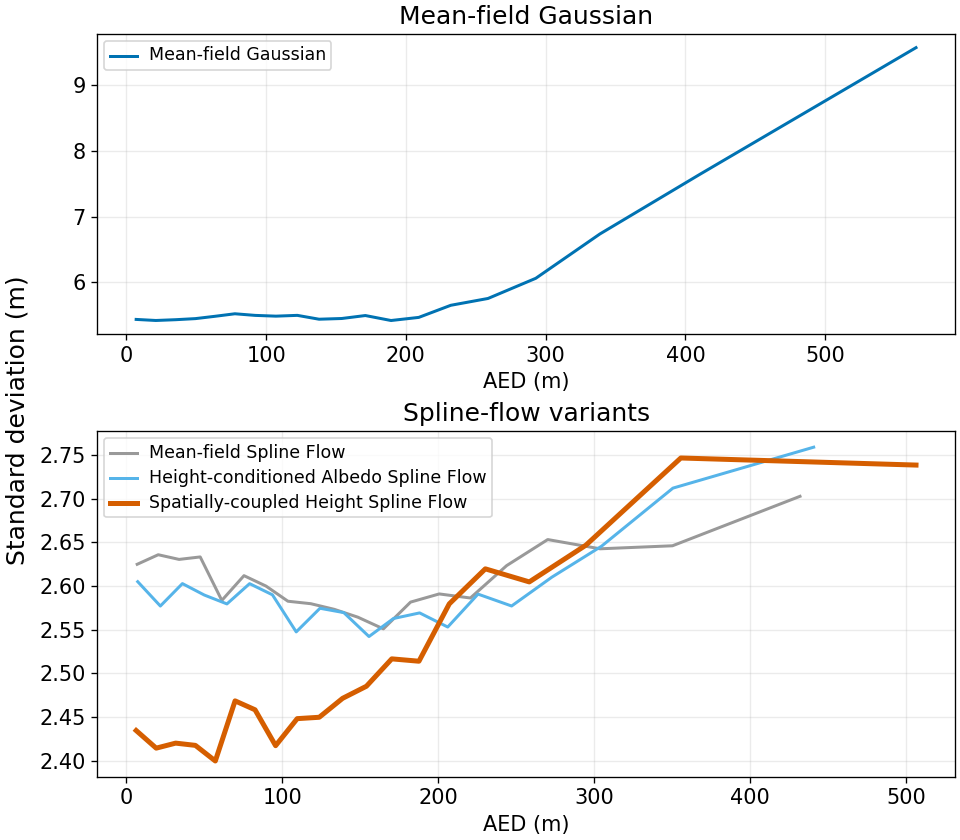}
    \caption{Absolute elevation error as a function of predicted elevation standard deviation for the four probabilistic variants, showing how estimated uncertainty relates to reconstruction error.}
    \label{fig:aed_vs_standard_deviation}
\end{figure}

\label{sec:surface_representation}

The height-grid representation models the terrain as a digital elevation model (DEM), assigning a single height value to each location on a reference plane that approximates the terrain surface. Height is measured along the plane normal. Compared with a
general volumetric representation, this reduces the reconstruction problem to estimating a two-dimensional grid.


Descent imagery samples the terrain non-uniformly: image pixels correspond to more densely spaced physical surface points near the landing region
and more widely spaced points toward the periphery. We therefore apply a fixed, dataset-specific coordinate warp:
\begin{equation}
    \mathbf{u}=W_{\mathcal{D}}(\boldsymbol{\xi}),
    \qquad
    W_{\mathcal{D}}:\Omega\rightarrow[0,1]^2,
    \label{eq:coordinate_warp}
\end{equation}
where $\boldsymbol{\xi}$ denotes a lateral surface coordinate and $\mathbf{u}$ is its normalized grid coordinate. The warp allocates more cells to the region receiving the greatest ray coverage.

The continuous height and albedo at $\boldsymbol{\xi}$ are obtained by bilinear interpolation:
\begin{equation}
\begin{aligned}
h(\boldsymbol{\xi})
&= \mathcal{B}(\mathbf{h},\mathbf{u}),\\
c(\boldsymbol{\xi})
&= \mathcal{B}(\boldsymbol{\mathbf{c}},\mathbf{u}).
\end{aligned}
\label{eq:grid_interpolation}
\end{equation}
where $\mathcal{B}$ denotes the bilinear sampling of the corresponding grid $R\times R$. We use bilinear interpolation to avoid discontinuities at cell boundaries and allow image-space gradients to update neighboring grid cells.

\subsection{Surface-to-Volume Conversion}
\label{sec:surface_to_volume}

The height field is converted into a volumetric density field
and rendered using volumetric ray-marching to synthesize
images from the known camera poses. This process is differentiable, allowing gradient-based optimization of the height and albedo parameters
to reduce differences between the rendered and
observed images. Let a three-dimensional point sampled along a camera ray be \begin{equation}
    \mathbf{x}
    =
    (x_\perp,\boldsymbol{\xi}),
    \label{eq:query_point}
\end{equation}
where $x_\perp$ is the coordinate along the dataset's vertical axis and $\boldsymbol{\xi}$ contains the two lateral coordinates. We define the signed height difference as
\begin{equation}
    d_{\mathcal{D}}(\mathbf{x})
    =
    s_{\mathcal{D}}
    \bigl[x_\perp-h(\boldsymbol{\xi})\bigr],
    \label{eq:signed_height}
\end{equation}
in the two normalized scene frames.

Volume density is defined using a sharp sigmoid transition:
\begin{equation}
    \sigma(\mathbf{x})
    =
    \sigma_{\max}
    \operatorname{sigmoid}
    \!\left(\kappa d_{\mathcal{D}}(\mathbf{x})\right),
    \label{eq:surface_density}
\end{equation}
where $\kappa$ controls the transition sharpness and $\sigma_{\max}$ controls the maximum opacity. Density is low before a ray intersects the surface and becomes high after the crossing. Consequently, volume rendering concentrates
the contribution near the surface crossing, while preserving differentiability with respect to height.

\subsection{Planetary Photometric Model}
\label{sec:photometric_model}

The surface-to-volume conversion defines the terrain
geometry for rendering, and each sampled volume point
is assigned an albedo from the surface grid. Predicting pixel intensities also requires modelling how the surface reflects light under the known illumination and viewing conditions. Our rendering formulation supports interchangeable, physically based reflectance models, allowing prior
knowledge of surface scattering and illumination
to inform the reconstruction.

The albedo is applied as an intrinsic spatial brightness multiplier. It is combined with a Hapke~\cite{Sato2014Hapke} reflectance factor:
\begin{equation}
    \mathbf{c}_{\mathrm{Moon}}(\mathbf{x})
    =
    c(\boldsymbol{\xi})
    \rho_{\mathrm{H}}
    \mathbf{1}_3.
    \label{eq:lunar_appearance}
\end{equation}


We use the compact Hapke form
\begin{equation}
\begin{aligned}
\rho_{\mathrm{H}}
&=
L_{\mathrm{S}}K\frac{\omega}{4}\\
&\quad\times
\left\{
P(g)
[1+B_{\mathrm{S0}}B_{\mathrm{S}}(g)]
+M
\right\}\\
&\quad\times
[1+B_{\mathrm{C0}}B_{\mathrm{C}}(g)]S.
\end{aligned}
\label{eq:hapke_reflectance}
\end{equation}
following the Lunar photometric formulation of Sato \emph{et al.}~\cite{Sato2014Hapke}. Here, $L_{\mathrm{S}}$ is the Lommel--Seeliger factor, $\omega$ is the single-scattering albedo, $P(g)$ is the particle phase function, $M$ is the multiple-scattering term, $B_{\mathrm{S}}$ and $B_{\mathrm{C}}$ are the shadow-hiding and coherent-backscatter opposition terms, and $S$ is the macroscopic roughness correction.

\subsection{Differentiable Volume Rendering}
\label{sec:volume_rendering}


We render the height--albedo grid from the known camera
poses to predict the pixel intensities of the descent
images. Comparing these predictions with the observed
intensities allows us to adjust the terrain parameters
so that the reconstructed surface explains the images.
The rendering process is differentiable, enabling
gradient-based optimization of the height and albedo
parameters using these image differences.

We compute the intensity of a given pixel in a rendered image  using
emission-absorption volume rendering~\cite{max1995optical},
as used in NeRF~\cite{Mildenhall2020-hc} and Nerfacto~\cite{nerfstudio2023}.

For each pixel in each image, the known camera
model defines a ray from the camera into the scene:
\begin{equation}
    \mathbf{r}_{n,p}(t)
    =
    \mathbf{o}_n+t\mathbf{d}_{n,p},
    \label{eq:camera_ray}
\end{equation}
where $\mathbf{o}_n$ is the camera centre and
$\mathbf{d}_{n,p}$ is the viewing direction,
accounting for lens distortion.

We sample points along the ray, ordered from nearest
to farthest from the camera. Each sample contributes
to the pixel according to its opacity and how much
it is obscured by nearer samples:
\begin{equation}
\begin{aligned}
\alpha_k
&= 1-\exp(-\sigma_k\Delta_k),\\
T_k
&= \exp\!\left(
-\sum_{j<k}\sigma_j\Delta_j
\right),
\end{aligned}
\label{eq:alpha_transmittance}
\end{equation}
where $\Delta_k=t_{k+1}-t_k$ is the spacing between
samples and $\sigma_k=\sigma(\mathbf{r}_{n,p}(t_k))$
is the density at sample $k$. The opacity $\alpha_k$
describes how strongly the sample interval blocks
light, while $T_k$ describes how much light passes
through the nearer intervals.

The pixel colour and depth are computed by combining
the sample colours and distances:
\begin{equation}
\begin{aligned}
\widehat{\mathbf{C}}(\mathbf{r})
&= \sum_k T_k\alpha_k\mathbf{c}_k,\\
\widehat{D}(\mathbf{r})
&= \sum_k T_k\alpha_k t_k,
\end{aligned}
\label{eq:rendered_outputs}
\end{equation}
where $\mathbf{c}_k$ is the colour at sample $k$ and
$T_k\alpha_k$ is its contribution to the pixel.

The rendering process is differentiable, allowing
the height and albedo parameters to be adjusted
during optimization to reduce differences between
the rendered and observed images.

\section{Surface Distribution Parameterizations}
\label{sec:surface_parameterizations}

\begin{figure*}[t]
    \centering
    \includegraphics[width=\textwidth]{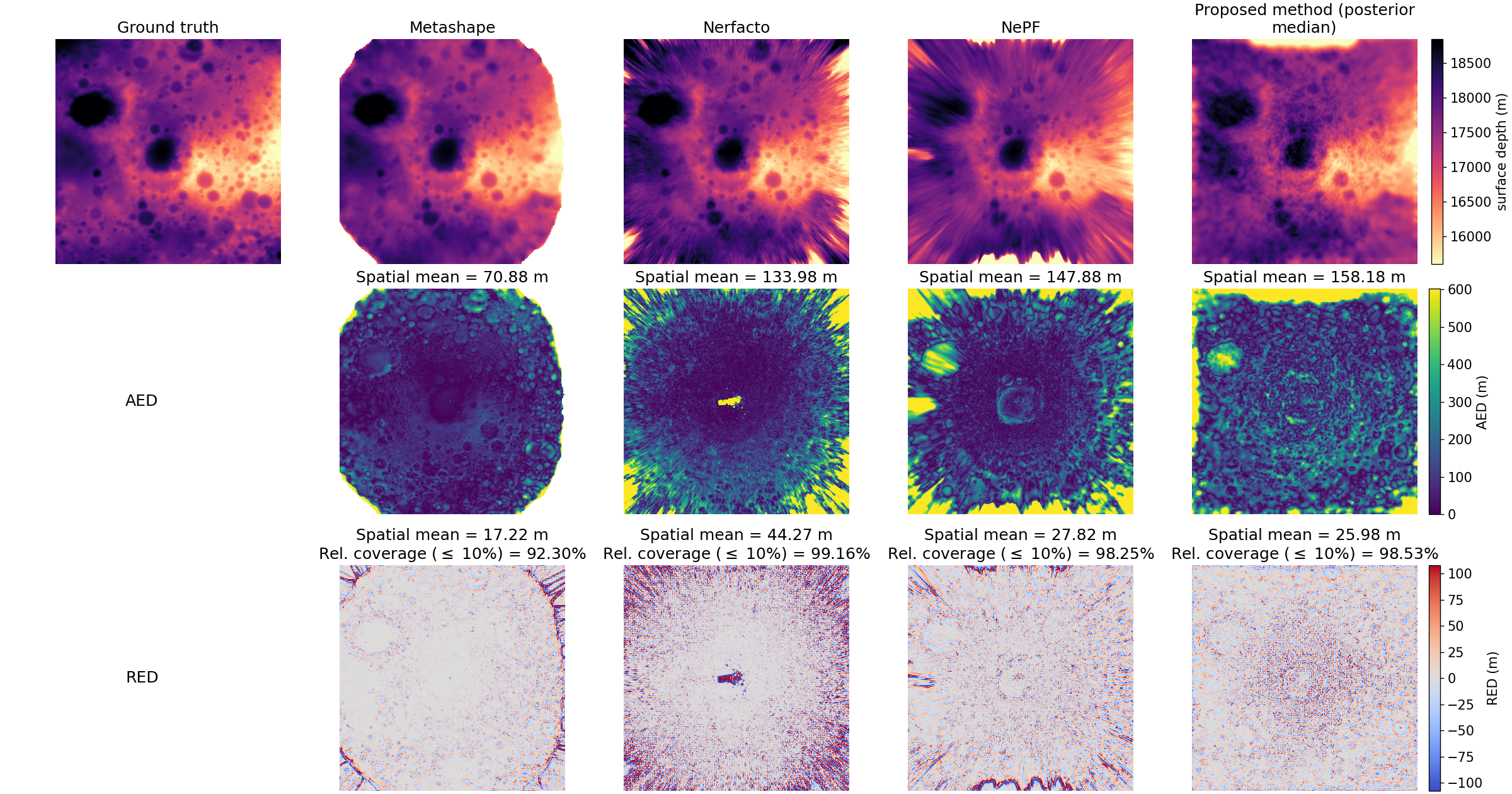}
    \caption{Lunar: Results obtained using the spatially coupled height spline flow and Metashape, NeRFacto, and NePF.}
    \label{fig:baseline_heightmap_comparison}
\end{figure*}

\begin{figure*}[t]
    \centering
    \includegraphics[width=\textwidth]{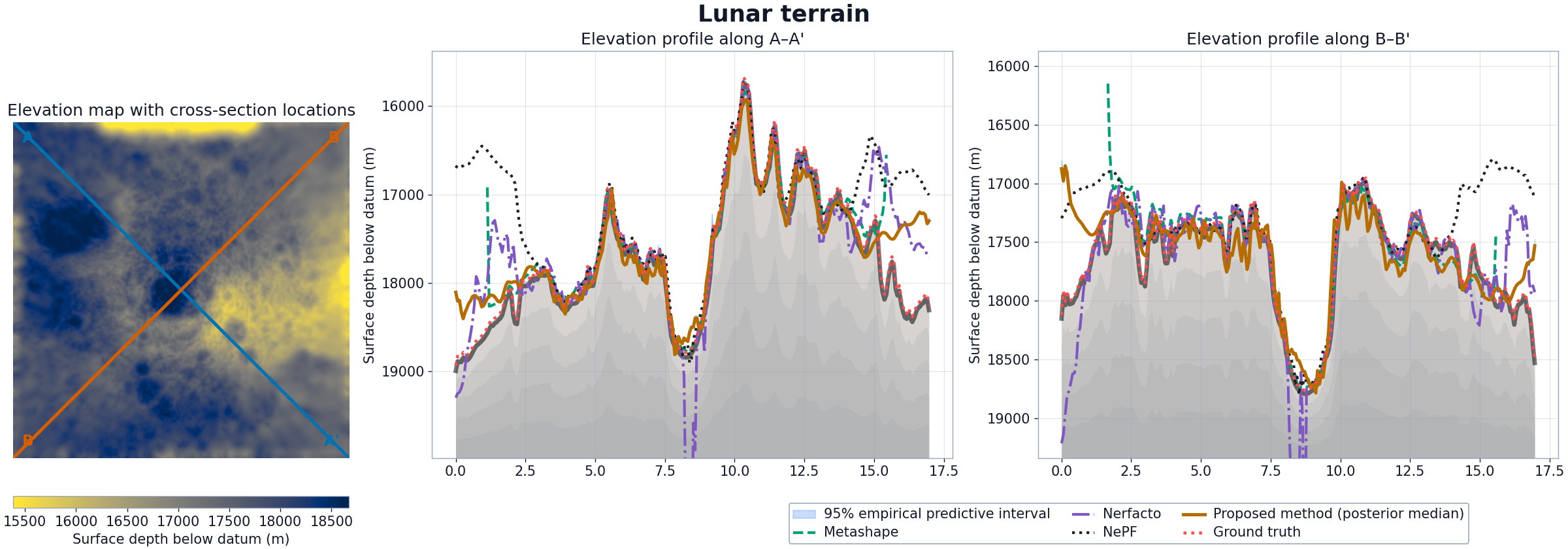}
    \caption{Lunar cross section results obtained using the spatially coupled height spline flow, and Metashape, NeRFacto and NePF.}
    \label{fig:diagonal_cross_section}
\end{figure*}

\begin{figure*}[t]
    \centering
    \includegraphics[width=\textwidth]{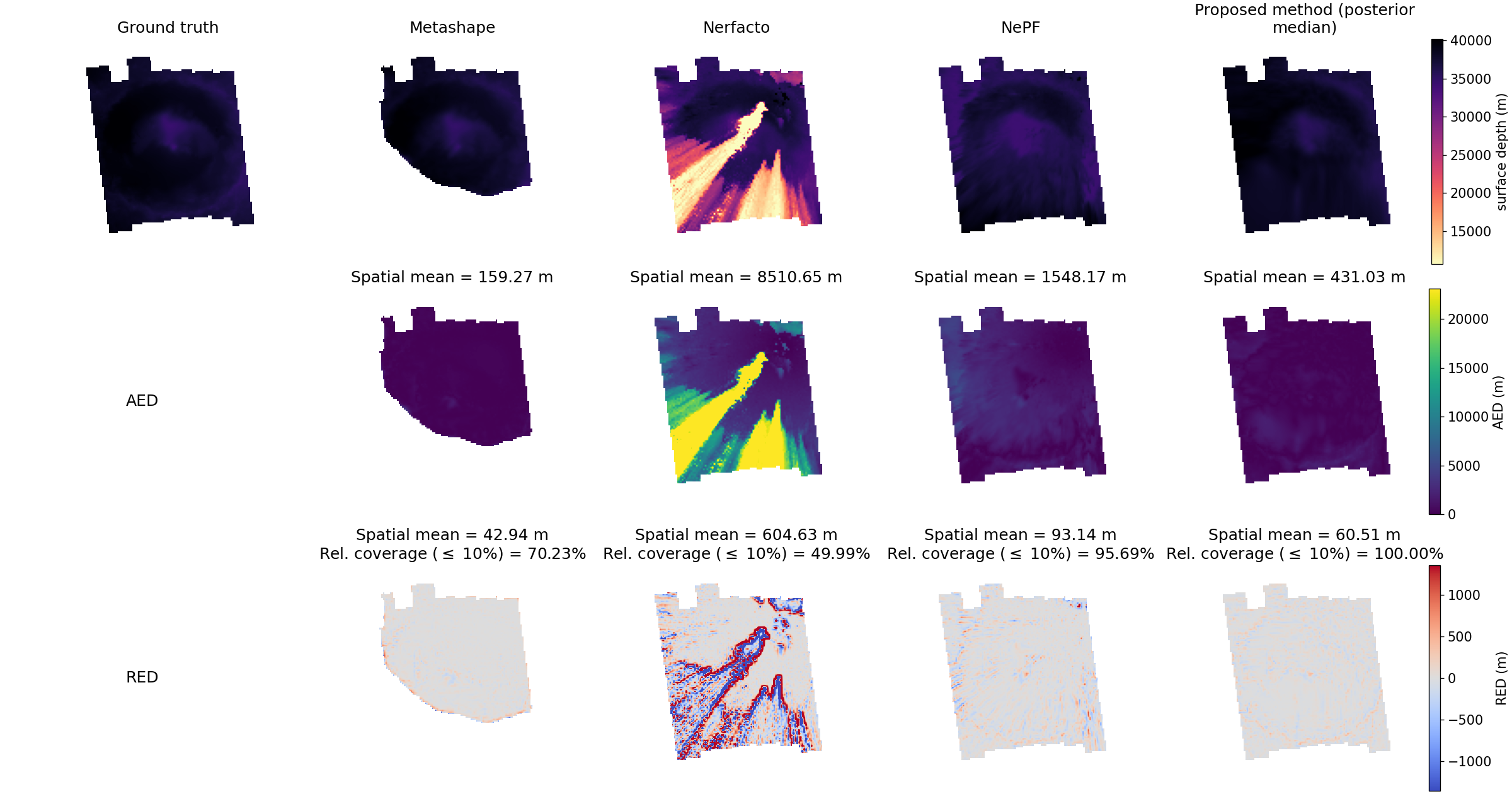}
    \caption{Mars: Results obtained using the spatially coupled height spline flow and Metashape, NeRFacto, and NePF.}
    \label{fig:mars_baseline_heightmap_comparison}
\end{figure*}

Building on the representation in
Section~\ref{sec:surface_representation}, we treat the
height and albedo grids, $\mathbf{h}$ and $\mathbf{c}$,
as uncertain quantities. A complete assignment of
their $2R^2$ values specifies one terrain, whose
images can be computed using the rendering process
described above. We therefore define
$Z=(\mathbf{h},\mathbf{c})$ and seek a joint
probability distribution over these values.
The approximate distribution $q_\theta(Z)$ represents possible terrains consistent with the observations and the prior assumptions. Each sample specifies one height--albedo grid, while variation across samples quantifies uncertainty in the reconstructed heights and albedos.

The parameters of the  posterior approximation \(\theta\) are
optimized during training. Variational inference casts the posterior
approximation as an optimization problem~\cite{blei2017variational}. The
standard objective is
\begin{equation}
\begin{aligned}
\mathcal{J}_{\mathrm{VI}}(\theta)
&=
\mathbb{E}_{Z\sim q_\theta}
\left[-\log p(\mathcal{D}\mid Z)\right]
\\
&\quad+
\beta D_{\mathrm{KL}}
\left(q_\theta(Z)\,\|\,p(Z)\right),
\end{aligned}
\label{eq:vi_objective}
\end{equation}
where the first term encourages sampled terrains whose rendered images are consistent with the
observations, and the second incorporates prior assumptions about plausible surfaces, constraining regions where the images provide insufficient evidence and discouraging physically implausible terrain configurations.

We compare four parameterizations of the variational
posterior distribution against a deterministic
(non-probabilistic) reference, using the same surface
representation, renderer, camera model, and
reconstruction objective. The deterministic
reference estimates a single height and albedo
value per cell. The \emph{Mean-field Gaussian} models each elevation and albedo value with an independent Gaussian distribution. The \emph{Mean-field Spline Flow} uses the same mean-field assumption, but replaces the Gaussian distributions with more flexible
multi-modal distributions. The
\emph{Height-conditioned Albedo Spline Flow} retains
independent elevation distributions but conditions
albedo on the sampled height field,
allowing dependence between terrain height and
albedo. The \emph{Spatially-coupled Height Spline Flow}
additionally allows dependence between heights
at different grid cells, enabling spatially
correlated terrain uncertainty.

The last three probabilistic variants use normalizing flows~\cite{rezende2015variational}, specifically Neural Spline Flows~\cite{neural_spline_flows}, to transform a simple base distribution into a flexible variational distribution capable of representing multimodal structure and complex dependencies between variables.
Let $F_\theta$ be an invertible, differentiable
transformation with learnable parameters $\theta$,
mapping a base sample $U$ to the terrain variables
$Z=(\mathbf{h},\mathbf{c})$:
\begin{equation}
\begin{aligned}
U
&\sim \mathcal{U}\!\left([-1,1]^{2N}\right),\\
Z
&= F_\theta(U),
\end{aligned}
\label{eq:normalizing_flow}
\end{equation}
where $N=R^2$ is the number of grid cells.
The invertibility of $F_\theta$ allows the
log-probability density of $Z$ to be evaluated
using the change-of-variables formula:
\begin{equation}
\begin{aligned}
\log q_\theta(Z)
&= \log p_U(U)\\
&\quad-
\log\left|
\det J_{F_\theta}(U)
\right|.
\end{aligned}
\label{eq:change_of_variables}
\end{equation}

$F_\theta$ is constructed using monotonic linear-rational spline transformations on ([-1,1]), parameterized by learnable spline parameters ($\phi$). These transformations provide sufficient flexibility to model complex bounded distributions while retaining efficient sampling and exact evaluation of the corresponding probability density~\cite{dolatabadi2020linear}.


\subsubsection{Mean-field Gaussian}
\label{sec:independent_gaussian}

The mean-field Gaussian model assigns separate learnable Gaussian distributions to height and albedo at each grid cell. For \(d\in\{H,C\}\),
\begin{equation}
\begin{aligned}
\epsilon_{d,i}
&\sim \mathcal{N}(0,1),\\
Z_{d,i}
&= \mu_{d,i}+\sigma_{d,i}\epsilon_{d,i},
\qquad
\sigma_{d,i}=\exp(\ell_{d,i}),
\end{aligned}
\label{eq:independent_gaussian}
\end{equation}
where \(\mu_{d,i}\) and \(\ell_{d,i}\) are the learnable mean and log-standard-deviation parameters, respectively. The corresponding distribution factorizes as
\begin{equation}
q_{\theta}^{\mathrm{mf\text{-}G}}(H,C)
=
\prod_{i=1}^{N}
q_{H,i}(H_i)\,q_{C,i}(C_i),
\label{eq:independent_gaussian_factorization}
\end{equation}
where \(q_{d,i}=\mathcal{N}(\mu_{d,i},\sigma_{d,i}^{2})\), \(i\) indexes the grid cells, and \(N=R^2\) is the total number of cells in the \(R\times R\) height--albedo grid.

This formulation provides a computationally efficient probabilistic extension of the deterministic model. However, each marginal is restricted to a symmetric, unimodal Gaussian density, and the mean-field factorization assumes independence between height and albedo and between different grid cells.
\subsubsection{Mean-field Spline Flow}
\label{sec:independent_spline}

The mean-field spline model assigns a separate learnable scalar transformation to height and albedo at each cell. For $d\in\{H,C\}$,
\begin{equation}
\begin{aligned}
U_{d,i}
&\sim \mathcal{U}(-1,1),\\
Z_{d,i}
&= S_{d,i}(U_{d,i};\phi_{d,i}).
\end{aligned}
\label{eq:independent_spline}
\end{equation}
Here, $S_{d,i}$ is a spline function with learnable parameters $\phi_{d,i}$. It converts uniformly sampled values into possible height or albedo values at cell $i$, allowing the shape of each cell's probability distribution to be learned from the images.
The corresponding distribution factorizes as
\begin{equation}
    q_\theta^{\mathrm{mf}}(H,C)
    =
    \prod_{i=1}^{N}
    q_{H,i}(H_i)\,q_{C,i}(C_i).
    \label{eq:independent_factorization}
\end{equation}
where $i$ indexes the grid cells and $N=R^2$ is the
total number of cells in the height--albedo grid.

Unlike a Gaussian mean-field approximation, the spline marginals can represent asymmetric bounded densities. However, this formulation still assumes independence between height and albedo and between different grid cells. 

\subsubsection{Height-conditioned Albedo Spline Flow}
\label{sec:conditional_spline}

The height-conditioned model introduces dependence between surface geometry and appearance. It uses the conditional factorization
\begin{equation}
    q_\theta^{\mathrm{AR}}(H,C)
    =
    q_H(H)\,q_C(C\mid H).
    \label{eq:conditional_factorization}
\end{equation}

Height values are first generated using independent spline transformations:
\begin{equation}
\begin{aligned}
U_{H,i}
&\sim \mathcal{U}(-1,1),\\
H_i
&= S_{H,i}(U_{H,i};\phi_{H,i}).
\end{aligned}
\label{eq:conditional_height}
\end{equation}

A neural conditioner then predicts the albedo-spline parameters from the complete sampled height grid:
\begin{equation}
\begin{aligned}
\phi_C
&= g_\theta\!\left(\gamma(H)\right),\\
C_i
&= S_{C,i}(U_{C,i};\phi_{C,i}),\\
U_{C,i}
&\sim \mathcal{U}(-1,1).
\end{aligned}
\label{eq:conditional_luminance}
\end{equation}
Here, $\gamma(\cdot)$ is a Fourier encoding~\cite{tancik2020fourier} and $g_\theta$ is a multilayer perceptron. The sampled height grid remains attached to the computation graph, allowing photometric gradients passing through the conditional albedo distribution to update the height distribution.

This factorization represents the ambiguity between geometry and appearance that occurs when similar image intensities can be explained by different combinations of elevation, albedo, and illumination. Heights remain independent before conditioning on appearance, so this model does not yet represent correlations among neighboring cells.

\subsubsection{Spatially-coupled Height Spline Flow}
\label{sec:coupled_spline}

The coupled-height model extends the preceding formulation by introducing spatial dependence within the height distribution:
\begin{equation}
    q_\theta^{\mathrm{AR+coupling}}(H,C)
    =
    q_H^{\mathrm{c}}(H)\,
    q_C(C\mid H).
    \label{eq:coupled_factorization}
\end{equation}

An initial height realization is produced by element-wise splines:
\begin{equation}
\begin{aligned}
H_i^{(0)}
&= S_{H,i}(U_{H,i};\phi_{H,i}),\\
U_H
&\sim \mathcal{U}(-1,1)^N.
\end{aligned}
\label{eq:initial_coupled_height}
\end{equation}

It is subsequently transformed by $K$ invertible checkerboard coupling layers with seven-bin splines:

\begin{equation}
\begin{aligned}
H^{(k)}
&= C_k\!\left(H^{(k-1)}\right),\\
H
&= H^{(K)},
\qquad k=1,\ldots,K.
\end{aligned}
\label{eq:height_coupling}
\end{equation}

Within each layer, one checkerboard partition remains unchanged while a convolutional conditioner predicts spline parameters for the complementary partition. The checkerboard parity alternates between consecutive layers, allowing information to propagate between neighboring cells while retaining a tractable triangular Jacobian. Albedo is then sampled conditionally on the final coupled height realization using Eq.~\eqref{eq:conditional_luminance}.

This formulation captures spatial dependencies between elevation values at different grid cells, allowing neighbouring regions to vary coherently rather than independently. In contrast, mean-field approaches model the variation at each cell separately and may therefore produce samples that are less spatially consistent or globally plausible.

\section{Variational Optimization}
\label{sec:optimization}

We estimate the height and albedo grids through
iterative optimization. Predicted pixel colours
are computed using the differentiable renderer as explained above and
compared with the observed descent images. Gradients
of the resulting reconstruction objective guide updates
to the parameters that determine the grid values.

For probabilistic variants, these updates optimize the parameters $\theta$ of the variational distribution $q_\theta$. At each iteration, we sample one complete height and albedo grid, defining one possible
terrain. We then select a small batch of valid pixels from the descent images and compute their predicted intensities along the corresponding camera rays using the sampled height-albedo grid and Hapke illumination in Eq.~\eqref{eq:hapke_reflectance}.

To encourage agreement between the rendered and
observed images, we define a photometric objective as the mean squared difference between their pixel
intensities, evaluated only at valid image pixels: 
\begin{equation}
    \mathcal{L}_{\mathrm{rgb}}
    =
    \frac{1}{|\mathcal{R}|}
    \sum_{\mathbf{r}\in\mathcal{R}}
    \left\|
    \widehat{\mathbf{C}}(\mathbf{r})
    -
    \mathbf{C}^{\star}(\mathbf{r})
    \right\|_2^2,
    \label{eq:rgb_loss}
\end{equation}
here $\mathcal{R}$ contains the camera rays
corresponding to the selected valid pixels,
$\widehat{C}(\mathbf{r})$ is the predicted intensity, and $C^{\star}(\mathbf{r})$ is the observed intensity. During optimization, gradients of this objective pass through the renderer to update the parameters controlling the terrain heights and albedos.

To accelerate the initial stage of optimization, we use a conventional photogrammetric reconstruction obtained from the same descent images to provide reference values for height and albedo. Before use, this reconstruction is refined by filling missing values and removing artifacts near the outer boundary. Let $\mathcal{V}_h$ and $\mathcal{V}_\ell$ denote the sets of grid cells with valid height and albedo reference values, respectively. We encourage agreement with these reference values through the following auxiliary objectives:
\begin{equation}
\begin{aligned}
\mathcal{L}_h
&=
\frac{1}{|\mathcal{V}_h|}
\sum_{i\in\mathcal{V}_h}
|h_i-h_i^{\mathrm{ref}}|,\\
\mathcal{L}_{c}
&=
\frac{1}{|\mathcal{V}_\ell|}
\sum_{i\in\mathcal{V}_\ell}
|c_i-c_i^{\mathrm{ref}}|.
\end{aligned}
\label{eq:mvs_losses}
\end{equation}


\(c_i^{\mathrm{ref}}\) represents a reference surface albedo that is independent of the current viewing and illumination conditions.

The KL divergence can be expressed in terms of the entropy of the variational posterior:
\begin{equation}
\begin{aligned}
D_{\mathrm{KL}}\left(q_\theta\,\|\,p\right)
&=
\mathbb{E}_{Z\sim q_\theta}
\left[
\log q_\theta(Z)-\log p(Z)
\right]
\\
&=
-\mathcal{H}(q_\theta)
-\mathbb{E}_{Z\sim q_\theta}\left[\log p(Z)\right],
\end{aligned}
\label{eq:kl_entropy}
\end{equation}
where
\begin{equation}
\mathcal{H}(q_\theta)
=
-\mathbb{E}_{Z\sim q_\theta}
\left[\log q_\theta(Z)\right]
\end{equation}
is the entropy of the approximate posterior.

For all probabilistic variants, we use a bounded uniform prior,
\begin{equation}
    p(Z)
    =
    \mathcal{U}\!\left([-1,1]^{2N}\right).
    \label{eq:uniform_prior}
\end{equation}
Since the log-density of this prior is constant over its support, the KL term differs from the negative entropy of \(q_\theta\) only by a constant.

For the mean-field Gaussian model, the entropy is the sum of the individual Gaussian entropies:
\begin{equation}
\begin{aligned}
\mathcal{H}\!\left[q_{\theta}^{\mathrm{mf\text{-}G}}\right]
&=
\sum_{i=1}^{N}
\sum_{d\in\{H,C\}}
\frac{1}{2}
\log\!\left(
2\pi e\,\sigma_{d,i}^{2}
\right)\\
&=
\sum_{i=1}^{N}
\sum_{d\in\{H,C\}}
\left[
\ell_{d,i}
+
\frac{1}{2}\log(2\pi e)
\right],
\end{aligned}
\label{eq:gaussian_entropy}
\end{equation}
where \(\ell_{d,i}=\log\sigma_{d,i}\). Since the second term is constant, the corresponding normalized negative-entropy term is
\begin{equation}
\mathcal{L}_{\mathrm{entropy}}^{\mathrm{mf\text{-}G}}
=
-\frac{1}{2N}
\sum_{i=1}^{N}
\sum_{d\in\{H,C\}}
\ell_{d,i}.
\label{eq:gaussian_entropy_loss}
\end{equation}

For the flow-based variants, the entropy is
\begin{equation}
\begin{aligned}
\mathcal{H}[q_\theta]
&= \mathcal{H}[p_U]\\
&\quad+
\mathbb{E}_{U}
\!\left[
\log|\det J_{F_\theta}(U)|
\right].
\end{aligned}
\label{eq:flow_entropy}
\end{equation}
The base-distribution entropy is constant. We therefore minimize the sampled negative forward log-Jacobian, normalized by the number of grid variables:
\begin{equation}
    \mathcal{L}_{\mathrm{entropy}}
    =
    -\frac{1}{2N}
    \log
    |\!\det J_{F_\theta}(U)|.
    \label{eq:flow_loss}
\end{equation}
The cached forward Jacobian is used directly, avoiding an unnecessary and potentially unstable inverse-flow evaluation.

For the mean-field spline model,
\begin{equation}
    \log|\det J_F|
    =
    \sum_{i=1}^{N}
    \sum_{d\in\{H,C\}}
    \log|S'_{d,i}|.
    \label{eq:independent_logdet}
\end{equation}
For the height-conditioned model, the triangular factorization gives
\begin{equation}
\begin{aligned}
\log|\det J_F|
&=
\sum_{i=1}^{N}\log|S'_{H,i}|\\
&\quad+
\sum_{i=1}^{N}
\log\left|
\frac{\partial C_i}
     {\partial U_{C,i}}
\right|.
\end{aligned}
\label{eq:conditional_logdet}
\end{equation}

For the coupled-height model, the coupling-layer Jacobians are included:

\begin{equation}
\begin{aligned}
\log|\det J_F|
&=
\sum_{i=1}^{N}\log|S'_{H,i}|\\
&\quad+
\sum_{k=1}^{K}
\log|\det J_{C_k}|\\
&\quad+
\sum_{i=1}^{N}
\log\left|
\frac{\partial C_i}
     {\partial U_{C,i}}
\right|.
\end{aligned}
\label{eq:coupled_logdet}
\end{equation}
Spline arguments are omitted in Eqs.~\eqref{eq:independent_logdet}--\eqref{eq:coupled_logdet} for compactness. For the deterministic grid, $\mathcal{L}_{\mathrm{entropy}}=0$.

We additionally apply a smoothness regularizer to the representative height map \(\bar{H}\). Each grid cell is divided into two triangles, and only slopes exceeding a threshold \(\tau_s\) are penalized:
\begin{equation}
\mathcal{L}_{\mathrm{smooth}}
=
\frac{1}{2}
\sum_{t\in\mathcal{T}}
A_t
\left[
\max\left(0,\|\nabla \bar{H}_t\|_2-\tau_s\right)
\right]^2,
\label{eq:smoothness_loss}
\end{equation}
where \(A_t\) and \(\nabla\bar{H}_t\) denote the area and constant height gradient of triangle \(t\), respectively. 

The complete per-iteration objective is
\begin{equation}
\begin{aligned}
\mathcal{L}(\theta)
&=
\lambda_{\mathrm{rgb}}\mathcal{L}_{\mathrm{rgb}}
+
\lambda_h\mathcal{L}_h\\
&\quad+
\lambda_{c}\mathcal{L}_{c}
+
\lambda_{\mathrm{entropy}}\mathcal{L}_{\mathrm{entropy}}
+\lambda_{\mathrm{smooth}}\mathcal{L}_{\mathrm{smooth}}.
\end{aligned}
\label{eq:complete_objective}
\end{equation}
The image and auxiliary objectives contract the distribution toward surfaces supported by the observations, while the entropy term discourages unsupported collapse to an arbitrarily narrow solution. The value of $\lambda_{\mathrm{entropy}}$ therefore affects both reconstruction accuracy and uncertainty calibration and must be held fixed across stochastic models or selected using a validation procedure.

\section{Implementation Details}
\label{sec:implementation_details}

All experiments use a $256\times256$ height--albedo grid. The stochastic models use a uniform base distribution on $[-1,1]$ and nine-bin monotonic linear-rational splines. The height-conditioned albedo model uses a two-frequency Fourier encoding of the sampled height grid followed by a three-layer multilayer perceptron. The spatially coupled model uses four checkerboard coupling layers with alternating parity. Each coupling conditioner contains two $5\times5$ convolutional layers with 64 hidden channels, Group Normalization, and SiLU activations, followed by a $1\times1$ output convolution that predicts the spline parameters. The output layer is initialized so that each coupling transform begins as the identity.

Height and albedo are bilinearly interpolated at every three-dimensional query point. Unless explicitly varied in an ablation, the surface-density parameters are fixed to $\kappa=100$ and $\sigma_{\max}=100$ in normalized renderer coordinates. One complete surface is sampled per optimization iteration and shared by all rays in that minibatch.

The deterministic and four stochastic models use identical input images, masks, known cameras, coordinate warps, ray sampling, rendering, and reconstruction objectives. They differ only in the parameterization of the posterior approximation and in whether entropy regularization is defined. This controlled design isolates the effect of probabilistic surface modeling and spatial coupling on reconstruction accuracy and uncertainty quality.

The Lunar Hapke parameters are held fixed rather than optimized jointly
with the terrain: $\omega=0.29$, $b=0.21$, $c=0.35$,
$B_{\mathrm{S0}}=0$, $h_{\mathrm{S}}=0.89$, $B_{\mathrm{C0}}=1.55$,
$h_{\mathrm{C}}=0.05$, and $\bar{\theta}=0.367$~rad. The porosity factor
is set to $K=1$. Only the spatial albedo multiplier is learned alongside
the terrain geometry. Fixing the Hapke parameters limits their ability
to compensate for geometric errors, although reflectance mismatch can
still affect the inferred terrain and its uncertainty.

For smoothness regularizer, we use \(\tau_s=0.7\) and activate this term after \(20{,}000\) optimization steps. This discourages unsupported local height variations without penalizing slopes below the specified threshold.


\section{Data}
\label{sec:data}

We evaluate the proposed methods primarily on a simulated Lunar descent sequence, following the general experimental setting of NePF~\cite{nepf}. The selected probabilistic model is additionally evaluated on a simulated Martian descent sequence to assess its applicability across different planetary environments. Both sequences simulate a predominantly nadir-facing descent using a $150^{\circ}$ fisheye camera and were generated with SIMply~\cite{Brydon2025SIMply}. Simulation provides exact camera geometry and reference terrain, allowing reconstruction accuracy and uncertainty calibration to be evaluated independently.

The Lunar sequence was generated from the GLD100 elevation product~\cite{Scholten2012GLD100}, together with spatially resolved Hapke parameter maps~\cite{Sato2014Hapke}. The reconstructed region covers approximately $100\times100$~km and contains cratered terrain with substantial spatial variation in slope, relief, and surface appearance. The sequence contains 30 images at a resolution of $1000\times1000$ pixels, with the camera descending toward the centre of the scene, as shown in Figure~\ref{fig:lunar_data}.

The Mars sequence was generated from a Mars Context Camera (CTX) DEM mosaic and a CTX normal-albedo mosaic covering part of Gale Crater~\cite{UCLMars3DOrbital}. The reconstructed region covers approximately $150\times220$~km and includes both relatively smooth terrain and higher-relief structures. The sequence contains 40 images at a resolution of $1024\times1024$ pixels, with the descent directed toward the upper-right part of the scene, as shown in Figure~\ref{fig:mars_data}.

For both datasets, binary masks exclude the black image borders outside the valid fisheye footprint. Masked pixels are not sampled during optimization and do not contribute to the image reconstruction objective. The two sequences are designed to reproduce the principal geometric difficulties of descent-image reconstruction. The trajectories are predominantly vertical, and the cameras remain approximately nadir-facing, producing substantially less lateral parallax than conventional orbital stereo. The Lunar sequence uses spatially varying Hapke surface parameters and a known solar illumination direction. 

\section{Experiment Setup} 
\subsection{Camera and Evaluation Protocol}

All reconstruction methods receive the same input images, valid-pixel masks, camera intrinsics, fisheye distortion parameters, and camera extrinsics.  Because the proposed method performs per-scene optimization rather than learning a predictor that generalizes between scenes, all descent images in a sequence are used during optimization. All methods are evaluated in the same metric coordinate system and on the same $256\times256$ output heightmap. The probabilistic methods are summarized using their posterior-median DEM for deterministic accuracy comparisons, with uncertainty metrics calculated from 64 posterior surface samples.

\subsection{Performance Metrics}
\label{sec:performance_metrics}
We evaluate two complementary properties: reconstruction accuracy and predictive uncertainty. 

Reconstruction accuracy is measured using \textit{Absolute Elevation Difference} (AED) and \textit{Relative Elevation Difference} (RED). Let $H$ denote the reference heightmap and $\widehat{H}$ a reconstructed heightmap. For deterministic methods, $\widehat{H}$ is the single estimated surface. For probabilistic methods, we evaluate each of $S=64$ jointly sampled heightmaps and report the median AED and RED across samples.\par
AED measures the mean absolute vertical error:
\begin{equation}
\mathrm{AED}(\widehat{H})
=
\frac{1}{|\mathcal{V}|}
\sum_{p\in\mathcal{V}}
\left|\widehat{H}(p)-H(p)\right|,
\label{eq:aed}
\end{equation}
where $\mathcal{V}$ is the set of valid evaluation pixels. AED measures global elevation accuracy, including systematic height offsets.\par
RED measures local terrain fidelity while reducing sensitivity to global elevation shifts. At each pixel, the reconstructed and reference elevations are centred using their respective mean elevations within a $1\,\mathrm{km}\times1\,\mathrm{km}$ window:
\begin{equation}
\begin{aligned}
\widehat{H}_{\mathrm{rel}}(p)
&= \widehat{H}(p)-\mu_{\widehat{H}}(p),\\
H_{\mathrm{rel}}(p)
&= H(p)-\mu_H(p).
\end{aligned}
\label{eq:relative_heights}
\end{equation}
Windows intersecting the reconstruction boundary are truncated to the valid heightmap domain. RED is then
\begin{equation}
\mathrm{RED}(\widehat{H})
=
\frac{1}{|\mathcal{V}|}
\sum_{p\in\mathcal{V}}
\left|\widehat{H}_{\mathrm{rel}}(p)-H_{\mathrm{rel}}(p)\right|.
\label{eq:red}
\end{equation}
This metric emphasizes local terrain variation while reducing sensitivity to global or slowly varying elevation offsets.

\subsection{Baselines}
\label{sec:baselines}

We compare the proposed method with three deterministic reconstruction baselines: Metashape, a conventional MVS system, and Nerfacto and NePF, two neural reconstruction methods. This comparison demonstrates that the proposed method retains broadly comparable accuracy in terms of AED and RED, while additionally quantifying elevation uncertainty at some expense to reconstruction accuracy.

\subsubsection{Metashape}

Agisoft Metashape~\cite{AgisoftMetashape} is a widely used photogrammetry system that combines Structure-from-Motion (SfM)~\cite{ullman1979interpretation} and Multi-View Stereo (MVS)~\cite{seitz2006comparison} in a single reconstruction pipeline. It performs feature detection and matching, bundle adjustment, dense depth-map estimation, point-cloud generation, mesh reconstruction, and texture mapping.

\subsubsection{Nerfacto}

Nerfacto~\cite{nerfstudio2023} is an efficient neural 3D reconstruction method based on NeRF~\cite{Mildenhall2020-hc}. It incorporates components from MIP-NeRF~360~\cite{barron2022mip} for modelling unbounded scenes and from Instant-NGP~\cite{muller2022instant} for faster optimization. These design choices allow Nerfacto to reconstruct detailed geometry and synthesize high-quality novel views from posed images. We adapt Nerfacto to support the 
same fisheye camera model and per-image masks used by the proposed method. Nerfacto is optimized independently for each scene using the same images and fixed camera poses. Its DEM is extracted on the common evaluation heightmap by casting vertical rays through the optimized radiance field and selecting the expected first-surface depth.

\subsubsection{NePF}

We also compare against Neural Planetary Fields (NePF)~\cite{nepf}, which is tailored for the task of planetary terrain reconstruction 
from descent imagery captured by predominantly nadir-facing fisheye cameras. That approach uses a height field similar to the proposed method. However, NePF predicts one elevation per surface location without quantifying elevation uncertainty.

\section{Results}

\subsection{Effect of Posterior Parameterization on Reconstruction}

We first evaluate the deterministic model and four posterior parameterizations in terms of reconstruction accuracy, local terrain fidelity, and predictive uncertainty.

We characterize predictive uncertainty using 64 samples. For visualization, we compute the pixelwise posterior median and predictive standard deviation:
\begin{equation}
\begin{aligned}
H_{\mathrm{med}}(p)
&= \operatorname{median}_{s=1,\ldots,S}H^{(s)}(p),\\
\sigma_H(p)
&= \sqrt{\frac{1}{S}\sum_{s=1}^{S}\left(H^{(s)}(p)-\overline{H}(p)\right)^2},
\end{aligned}
\label{eq:predictive_height_statistics}
\end{equation}
where $\overline{H}(p)$ is the sample mean.

As expected, the spatially-coupled height spline flow achieves the strongest overall performance, yielding the lowest mean AED \(158.18\,\mathrm{m}\) and RED \(25.98\,\mathrm{m}\) among all variants, as shown in Figure~\ref{fig:five_variant_heightmap_comparison}. It also produces the lowest mean posterior elevation standard deviation \(2.52\,\mathrm{m}\) among the probabilistic models, compared to \(5.97\,\mathrm{m}\) for the mean-field Gaussian and approximately \(2.6\,\mathrm{m}\) for the other spline variants. This improvement is attributed to its ability to jointly model spatial dependencies between elevations and the dependence of colour on elevation, while retaining the flexibility to represent multi-modal posterior distributions. Notably, the spatially-coupled model exhibits locally elevated RED and posterior standard deviation in the central region, where limited parallax arising from the descent trajectory leads to greater ambiguity in surface elevation. This shows that the model is capable of capturing uncertainty arising from weak geometric constraints.

Furthermore, the mean-field spline flow substantially outperforms the mean-field Gaussian, particularly near the terrain boundaries, where observations are predominantly affected by strong fisheye distortion. This improvement highlights the importance of flexible, non-Gaussian posterior approximations for representing the more complex elevation distributions arising in poorly constrained regions. Across all variational approximations, regions near craters consistently exhibit higher reconstruction errors and larger posterior standard deviations. This spatial correspondence demonstrates that the variational inference framework successfully captures regions of greater reconstruction uncertainty.

\begin{figure*}[t]
    \centering
    \includegraphics[width=\textwidth]{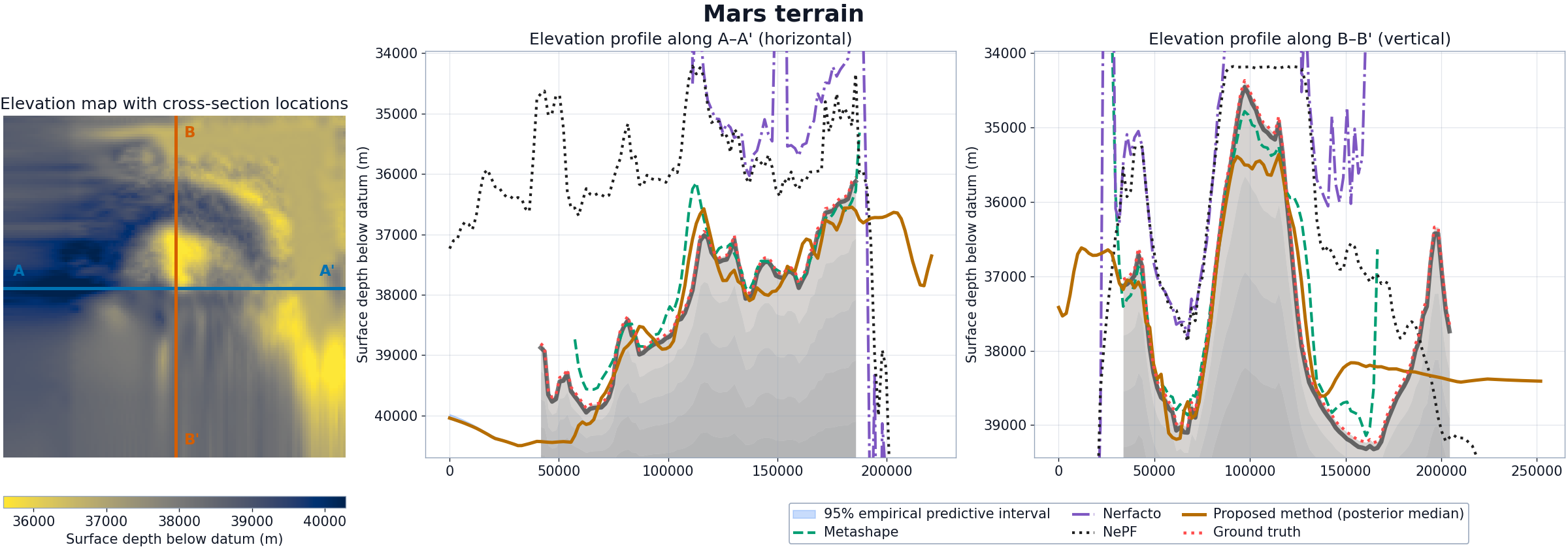}
    \caption{Mars cross section results obtained using the spatially coupled height spline flow, and Metashape, NeRFacto and NePF.}
    \label{fig:mars_baseline_heightmap_comparison_crosssection}
\end{figure*}

We also compare the predicted standard deviation with the AED using error bins of equal population as shown in the figure~\ref{fig:aed_vs_standard_deviation}, after excluding the upper \(5\%\) tails. This assesses whether larger reconstruction errors are associated with greater predicted uncertainty. The Mean-field Gaussian is shown on a separate scale because both its error and uncertainty are substantially larger: its standard deviation increases from approximately \(5.4\) to \(9.6\,\mathrm{m}\), whereas the spline-based models remain between approximately \(2.4\) and \(2.8\,\mathrm{m}\). Within the spline variants, the spatially coupled model exhibits the clearest increase in predicted uncertainty as AED increases. This association shows that spatial coupling makes the posterior spread more responsive to more uncertain terrain regions. This is because spatial coupling allows neighbouring elevations to vary coherently, accommodating greater geometric uncertainty without introducing local surface inconsistencies.

\subsection{Comparison with Established Terrain Reconstruction Methods}
\label{sec:baseline_comparison}

To place the proposed approach in the context of established terrain-reconstruction techniques, we compare the spatially coupled posterior model with Metashape, Nerfacto, and NePF in terms of global elevation accuracy, local terrain fidelity, and cross-sectional reconstruction quality.

Compared to existing reconstruction methods, the proposed approach achieves a favorable balance between elevation accuracy and spatial coverage, as shown in Figure~\ref{fig:baseline_heightmap_comparison}. It achieves an AED of \(158.18\,\mathrm{m}\), a RED of \(25.98\,\mathrm{m}\), and a relative coverage of \(98.53\%\), where coverage represents the proportion of ground-truth pixels reconstructed with no more than \(10\%\) relative elevation error. The proposed method achieves a lower RED than both Nerfacto (\(44.27\,\mathrm{m}\)) and NePF (\(27.82\,\mathrm{m}\)), suggesting improved relative elevation accuracy. Its relative coverage is also slightly higher than NePF (\(98.25\%\)) and substantially higher than Metashape (\(92.30\%\)), while remaining close to Nerfacto (\(99.16\%\)). Although Metashape achieves the lowest AED and RED within its reconstructed regions, its lower coverage shows that this accuracy comes at the expense of reconstructing some terrain regions, potentially those with insufficient geometric constraints. In contrast, the proposed method maintains high coverage while achieving competitive elevation accuracy across the surface. This is particularly important for descent-phase imagery, where limited parallax and uneven observational coverage can make certain regions difficult to reconstruct reliably. 

The elevation profiles along the two diagonals of the evaluation region, shown in Figure~\ref{fig:diagonal_cross_section}, further demonstrate the reconstruction accuracy of the proposed method. Across both transects, the proposed posterior median closely follows the principal crater-scale elevation variations, reducing the large deviations observed in Nerfacto and NePF. Although Metashape achieves lower elevation errors along the valid portions of both transects, its reconstruction is limited by incomplete spatial coverage. In contrast, the proposed method provides a more complete representation of the terrain while also quantifying elevation uncertainty, offering a useful indication of reconstruction confidence in regions with limited geometric constraints. These improvements are attributed to the combination of a physically informed surface representation and a flexible probabilistic formulation that captures spatial dependencies and accommodates geometric ambiguities, particularly in regions where conventional multi-view reconstruction methods struggle to establish reliable correspondences. Moreover, unlike deterministic baselines, the proposed probabilistic formulation also estimates elevation uncertainty, providing additional information about the reliability of the reconstructed terrain in geometrically ambiguous regions.

The proposed method demonstrates strong performance on Mars terrain, achieving a favorable balance between reconstruction accuracy and spatial coverage, as shown in figure~\ref{fig:mars_baseline_heightmap_comparison} and figure~\ref{fig:mars_baseline_heightmap_comparison_crosssection}. It achieves a RED of \(60.51\,\mathrm{m}\), substantially outperforming Nerfacto (\(604.63\,\mathrm{m}\)) and NePF (\(93.14\,\mathrm{m}\)), while attaining the highest relative coverage of \(100.00\%\), compared to \(70.23\%\) for Metashape, \(49.99\%\) for Nerfacto, and \(95.69\%\) for NePF. Although Metashape achieves a lower RED of \(42.94\,\mathrm{m}\), its considerably lower coverage shows that this higher accuracy comes at the expense of reconstruction completeness. In contrast, the proposed method maintains a high relative elevation accuracy throughout the evaluation region, demonstrating greater robustness to the geometric ambiguities present in the images of the descent-phase. These results further demonstrate the benefit of spatially coupled probabilistic reconstruction in preserving Mars terrain structure while providing more complete surface coverage. This is due to the physics-informed formulation and probabilistic spatial coupling modeling, which together help to preserve the terrain structure in geometrically ambiguous regions.

\section{Conclusion}
\label{sec:conclusion}

We presented an uncertainty-aware framework for reconstructing planetary digital elevation models from descent-phase imagery. Experiments on simulated lunar and Mars descent sequences demonstrated the benefits of modelling spatial dependencies between terrain elevations, with the Spatially-coupled Height Spline Flow achieving the lowest AED and RED among the evaluated model variants. Compared with established reconstruction methods, the proposed approach achieved lower RED than Nerfacto and NePF and higher relative coverage than Metashape, while also providing spatially varying estimates of elevation uncertainty. Despite these promising results, the uncertainty bands remain overly narrow in some regions. Approximations in surface normal computation may introduce systematic errors into the reconstruction, affecting both the accuracy of the posterior median and the reliability of the estimated uncertainty. Additionally, the fixed structure of the checkerboard coupling architecture may limit its ability to capture more complex spatial dependencies. Future work will therefore explore more flexible coupling architectures and more accurate surface normal computation to improve reconstruction accuracy and uncertainty calibration. While the proposed framework offers a promising approach to offline planetary mapping, further validation using real mission imagery is needed. Improving computational efficiency for real-time operation and investigating how the estimated uncertainty can be incorporated into downstream GNC systems are particularly interesting directions for supporting autonomous decision-making during planetary descent. 

\bibliographystyle{IEEEtran}
\bibliography{references.bib}

@article{fergason2017slopes,
  author  = {Fergason, Robin L. and Kirk, Randolph L. and
             Cushing, Glen E. and Galuszka, Donna M. and
             Golombek, Matthew P. and Hare, Trent M. and
             Howington-Kraus, Elpitha and Kipp, Devin M. and
             Redding, Bonnie L.},
  title   = {Analysis of Local Slopes at the {InSight} Landing Site on {Mars}},
  journal = {Space Science Reviews},
  year    = {2017},
  volume  = {211},
  number  = {1--4},
  pages   = {109--133},
  doi     = {10.1007/s11214-016-0292-x}
}

@INPROCEEDINGS{9843350,
  author={Hook, Joshua Vander and Schwartz, Russell and Ebadi, Kamak and Coble, Kyle and Padgett, Curtis},
  booktitle={2022 IEEE Aerospace Conference (AERO)}, 
  title={Topographical Landmarks for Ground-Level Terrain Relative Navigation on Mars}, 
  year={2022},
  volume={},
  number={},
  pages={1-6},
  doi={10.1109/AERO53065.2022.9843350}}

@INPROCEEDINGS{7500597,
  author={Ono, Masahiro and Rothrock, Brandon and Almeida, Eduardo and Ansar, Adnan and Otero, Richard and Huertas, Andres and Heverly, Matthew},
  booktitle={2016 IEEE Aerospace Conference}, 
  title={Data-driven surface traversability analysis for Mars 2020 landing site selection}, 
  year={2016},
  volume={},
  number={},
  pages={1-12},
  doi={10.1109/AERO.2016.7500597}}

@article{mcewen2024hirise,
  author  = {McEwen, A. S. and Byrne, S. and Hansen, C. and
             Daubar, I. J. and Sutton, S. and Dundas, C. M. and
             Bardabelias, N. and Baugh, N. and Bergstrom, J. and
             Beyer, R. and Block, K. M. and Bray, V. J. and
             Bridges, J. C. and Chojnacki, M. and Conway, S. J. and
             Delamere, W. A. and Ebben, T. and Espinosa, A. and
             Fennema, A. and Grant, J. and Gulick, V. C. and
             Herkenhoff, K. E. and Heyd, R. and Leis, R. and
             Ojha, L. and Papendick, S. and Schaller, C. and
             Thomas, N. and Tornabene, L. L. and Weitz, C. M. and
             Wilson, S. A.},
  title   = {The high-resolution imaging science experiment ({HiRISE})
             in the {MRO} extended science phases (2009--2023)},
  journal = {Icarus},
  year    = {2024},
  volume  = {419},
  pages   = {115795},
  doi     = {10.1016/j.icarus.2023.115795}
}

@article{gwinner2016hrsc,
  author  = {Gwinner, K. and Jaumann, R. and Hauber, E. and
             Hoffmann, H. and Heipke, C. and Oberst, J. and
             Neukum, G. and Ansan, V. and Bostelmann, J. and
             Dumke, A. and Elgner, S. and Erkeling, G. and
             Fueten, F. and Hiesinger, H. and Hoekzema, N. M. and
             Kersten, E. and Loizeau, D. and Matz, K.-D. and
             McGuire, P. C. and Mertens, V. and Michael, G. and
             Pasewaldt, A. and Pinet, P. and Preusker, F. and
             Reiss, D. and Roatsch, T. and Schmidt, R. and
             Scholten, F. and Spiegel, M. and Stesky, R. and
             Tirsch, D. and van Gasselt, S. and Walter, S. and
             W{\"a}hlisch, M. and Willner, K.},
  title   = {The High Resolution Stereo Camera ({HRSC}) of
             {Mars Express} and its approach to science analysis
             and mapping for {Mars} and its satellites},
  journal = {Planetary and Space Science},
  year    = {2016},
  volume  = {126},
  pages   = {93--138},
  doi     = {10.1016/j.pss.2016.02.014}
}

@inproceedings{nerfacto,
  author    = {Tancik, Matthew and Weber, Ethan and Ng, Evonne and Li, Ruilong and Yi, Brent and Kerr, Justin and Wang, Terrance and Kristoffersen, Alexander and Austin, Jake and Salahi, Kamyar and Ahuja, Abhik and McAllister, David and Kanazawa, Angjoo},
  title     = {Nerfstudio: A Modular Framework for Neural Radiance Field Development},
  booktitle = {ACM SIGGRAPH},
  year      = {2023}
}

@article{gaussian_splatting,
  author  = {Kerbl, Bernhard and Kopanas, Georgios and Leimk{\"u}hler, Thomas and Drettakis, George},
  title   = {3D Gaussian Splatting for Real-Time Radiance Field Rendering},
  journal = {ACM Transactions on Graphics},
  year    = {2023},
  volume  = {42},
  number  = {4}
}

@inproceedings{neural_spline_flows,
  author    = {Durkan, Conor and Bekasov, Artur and Murray, Iain and Papamakarios, George},
  title     = {Neural Spline Flows},
  booktitle = {Advances in Neural Information Processing Systems},
  year      = {2019}
}

@misc{metashape,
  author = {{Agisoft LLC}},
  title  = {{Agisoft Metashape} User Manual},
  year   = {2024},
  note   = {Software documentation}
}

@misc{planetary_stereo_dem,
  author = {Kirk, Randolph L. and Howington-Kraus, Elpitha and Redding, Bonnie and Galuszka, Donna and Hare, Trent M. and Archinal, Brent A. and Soderblom, Laurence A. and Barrett, Jay M.},
  title  = {High-Resolution Topomapping of Candidate Mars Exploration Rover Landing Sites with Mars Orbiter Camera Narrow-Angle Images},
  year   = {2003},
  note   = {Journal of Geophysical Research: Planets}
}

@misc{lunar_dem,
  author = {Scholten, Frank and Oberst, J{\"u}rgen and Matz, Klaus-Dieter and Roatsch, Thomas and W{\"a}hlisch, Martin and Speyerer, Emerson J. and Robinson, Mark S.},
  title  = {{GLD100}: The Near-Global Lunar 100 m Raster DTM from LROC WAC Stereo Image Data},
  year   = {2012},
  note   = {Journal of Geophysical Research: Planets}
}

@misc{mars_dem,
  author = {Fergason, Robin L. and Hare, Trent M. and Laura, Jason},
  title  = {{HRSC} and {MOLA} Blended Digital Elevation Model at 200 m v2},
  year   = {2018},
  note   = {Astrogeology PDS Annex}
}

@InProceedings{nepf,
    author    = {de Almeida, Melonie and Brydon, George and Persaud, Divya M. and Williamson, John H. and Henderson, Paul},
    title     = {Neural 3D Reconstruction of Planetary Surfaces from Descent-Phase Wide-Angle Imagery},
    booktitle = {Proceedings of the IEEE/CVF Conference on Computer Vision and Pattern Recognition (CVPR) Workshops},
    month     = {June},
    year      = {2026},
    pages     = {10174-10182}
}

@inproceedings{probnerf,
  title={Probnerf: Uncertainty-aware inference of 3d shapes from 2d images},
  author={Hoffman, Matthew D and Le, Tuan Anh and Sountsov, Pavel and Suter, Christopher and Lee, Ben and Mansinghka, Vikash K and Saurous, Rif A},
  booktitle={International Conference on Artificial Intelligence and Statistics},
  pages={10425--10444},
  year={2023},
  organization={PMLR}
}

@inproceedings{bayesrays,
  title={Bayes' rays: Uncertainty quantification for neural radiance fields},
  author={Goli, Lily and Reading, Cody and Sell{\'a}n, Silvia and Jacobson, Alec and Tagliasacchi, Andrea},
  booktitle={2024 IEEE/CVF Conference on Computer Vision and Pattern Recognition (CVPR)},
  pages={20061--20070},
  year={2024},
  organization={IEEE}
}

@inproceedings{horseshoe_splatting,
  title={Horseshoe Splatting: Handling Structural Sparsity for Uncertainty-Aware Gaussian-Splatting Radiance Field Rendering},
  author={Wu, Feng and Chan, Tsai Hor and Chen, Yihang and Zhu, Lingting and Yin, Guosheng and Yu, Lequan},
  booktitle={International Conference on Learning Representations},
  volume={2026},
  pages={825--843},
  year={2026}
}

@article{Hynek2010,
  author  = {Hynek, B. M.},
  title   = {Extraterrestrial digital elevation models: Constraints on planetary evolution, with focus on Mars},
  journal = {International Journal of Remote Sensing},
  year    = {2010},
  volume  = {31},
  number  = {23},
  pages   = {6259--6274},
  doi     = {10.1080/01431160903403078},
  url     = {https://doi.org/10.1080/01431160903403078}
}

@String(CVPR= {IEEE Conf. Comput. Vis. Pattern Recog.})

@String(TOG= {ACM Trans. Graph.})

@String(CVPR  = {CVPR})

@String(TOG   = {ACM TOG})

@article{soderblom2007topography,
  title={Topography and geomorphology of the Huygens landing site on Titan},
  author={Soderblom, Laurence A and Tomasko, Martin G and Archinal, Brent A and Becker, Tammy L and Bushroe, Michael W and Cook, Debbie A and Doose, Lyn R and Galuszka, Donna M and Hare, Trent M and Howington-Kraus, Elpitha and others},
  journal={Planetary and Space Science},
  volume={55},
  number={13},
  pages={2015--2024},
  year={2007},
  publisher={Elsevier}
}

@article{daudon2020huygens,
  author  = {Daudon, C. and Lucas, A. and Rodriguez, S. and
             Jacquemoud, S. and Escalante L{\'o}pez, A. and
             Grieger, B. and others},
  title   = {A New Digital Terrain Model of the {Huygens} Landing Site
             on {Saturn}'s Largest Moon, {Titan}},
  journal = {Earth and Space Science},
  volume  = {7},
  pages   = {e2020EA001127},
  year    = {2020},
  doi     = {10.1029/2020EA001127}
}

@article{hapke1981bidirectional,
  author  = {Hapke, Bruce},
  title   = {Bidirectional reflectance spectroscopy: 1. Theory},
  journal = {Journal of Geophysical Research: Solid Earth},
  volume  = {86},
  number  = {B4},
  pages   = {3039--3054},
  year    = {1981},
  doi     = {10.1029/JB086iB04p03039}
}

@inproceedings{rezende2015normalizing,
  author    = {Rezende, Danilo and Mohamed, Shakir},
  title     = {Variational Inference with Normalizing Flows},
  booktitle = {Proceedings of the 32nd International Conference on Machine Learning},
  series    = {Proceedings of Machine Learning Research},
  volume    = {37},
  pages     = {1530--1538},
  year      = {2015},
  publisher = {PMLR},
  url       = {https://proceedings.mlr.press/v37/rezende15.html}
}

@inproceedings{durkan2019spline,
  author    = {Durkan, Conor and Bekasov, Artur and Murray, Iain and Papamakarios, George},
  title     = {Neural Spline Flows},
  booktitle = {Advances in Neural Information Processing Systems},
  volume    = {32},
  year      = {2019},
  publisher = {Curran Associates, Inc.},
  url       = {https://proceedings.neurips.cc/paper/2019/hash/7ac71d433f282034e088473244df8c02-Abstract.html}
}

@article{rupnik2017micmac,
  title={MicMac--a free, open-source solution for photogrammetry},
  author={Rupnik, Ewelina and Daakir, Mehdi and Pierrot Deseilligny, Marc},
  journal={Open geospatial data, software and standards},
  volume={2},
  number={1},
  pages={14},
  year={2017},
  publisher={Springer}
}

@article{Mildenhall2020-hc,
  title={Nerf: Representing scenes as neural radiance fields for view synthesis},
  author={Mildenhall, Ben and Srinivasan, Pratul P and Tancik, Matthew and Barron, Jonathan T and Ramamoorthi, Ravi and Ng, Ren},
  journal={Communications of the ACM},
  volume={65},
  number={1},
  pages={99--106},
  year={2021},
  publisher={ACM New York, NY, USA}
}

@inproceedings{nerfstudio2023,
  title        = {Nerfstudio: A Modular Framework for Neural Radiance Field Development},
  author       = {Matthew Tancik and Ethan Weber and Evonne Ng and Ruilong Li and Brent Yi and Justin Kerr and Terrance Wang and Alexander Kristoffersen and Jake Austin and Kamyar Salahi and Abhik Ahuja and David McAllister and Angjoo Kanazawa},
  booktitle    = {ACM SIGGRAPH 2023 Conference Proceedings},
  year         = {2023},
  url          = {https://docs.nerf.studio},
}

@article{max1995optical,
  author  = {Max, Nelson},
  title   = {Optical Models for Direct Volume Rendering},
  journal = {IEEE Transactions on Visualization and Computer Graphics},
  volume  = {1},
  number  = {2},
  pages   = {99--108},
  year    = {1995},
  doi     = {10.1109/2945.468400}
}

@inproceedings{tancik2020fourier,
  author    = {Tancik, Matthew and Srinivasan, Pratul P. and
               Mildenhall, Ben and Fridovich-Keil, Sara and
               Raghavan, Nithin and Singhal, Utkarsh and
               Ramamoorthi, Ravi and Barron, Jonathan T. and Ng, Ren},
  title     = {Fourier Features Let Networks Learn High Frequency
               Functions in Low Dimensional Domains},
  booktitle = {Advances in Neural Information Processing Systems},
  volume    = {33},
  pages     = {7537--7547},
  year      = {2020},
  publisher = {Curran Associates, Inc.}
}

@article{ullman1979interpretation,
  title={The interpretation of structure from motion},
  author={Ullman, Shimon},
  journal={Proceedings of the Royal Society of London. Series B. Biological Sciences},
  volume={203},
  number={1153},
  pages={405--426},
  year={1979},
  publisher={The Royal Society London}
}

@inproceedings{seitz2006comparison,
  title={A comparison and evaluation of multi-view stereo reconstruction algorithms},
  author={Seitz, Steven M and Curless, Brian and Diebel, James and Scharstein, Daniel and Szeliski, Richard},
  booktitle={2006 IEEE computer society conference on computer vision and pattern recognition (CVPR'06)},
  volume={1},
  pages={519--528},
  year={2006},
  organization={IEEE}
}

@inproceedings{barron2022mip,
  title={Mip-nerf 360: Unbounded anti-aliased neural radiance fields},
  author={Barron, Jonathan T and Mildenhall, Ben and Verbin, Dor and Srinivasan, Pratul P and Hedman, Peter},
  booktitle={Proceedings of the IEEE/CVF conference on computer vision and pattern recognition},
  pages={5470--5479},
  year={2022}
}

@article{Brydon2025SIMply,
  author  = {Brydon, George},
  title   = {Image Simulation for Camera Development---Python Image Simulator for Planetary Exploration (SIMply)},
  journal = {Space Science and Technology},
  year    = {2025},
  volume  = {5},
  pages   = {0319},
  doi     = {10.34133/space.0319}
}

@article{Scholten2012GLD100,
  author  = {Scholten, F. and Oberst, J. and Matz, K.-D. and Roatsch, T. and W{\"a}hlisch, M. and Speyerer, E. J. and Robinson, M. S.},
  title   = {GLD100: The near-global lunar 100 m raster DTM from LROC WAC stereo image data},
  journal = {Journal of Geophysical Research: Planets},
  year    = {2012},
  volume  = {117},
  number  = {E12},
  pages   = {E00H17},
  doi     = {10.1029/2011JE003926}
}

@article{Sato2014Hapke,
  author  = {Sato, H. and Robinson, M. S. and Hapke, B. and Denevi, B. W. and Boyd, A. K.},
  title   = {Resolved Hapke parameter maps of the Moon},
  journal = {Journal of Geophysical Research: Planets},
  year    = {2014},
  volume  = {119},
  number  = {8},
  pages   = {1775--1805},
  doi     = {10.1002/2013JE004580}
}

@misc{UCLMars3DOrbital,
  author       = {Persaud, Divya M.},
  title        = {On Multi-Resolution 3D Orbital Imagery and Visualisation for Mars Geological Analysis},
  howpublished = {UCL Discovery},
  note         = {University College London repository},
  year         = {2022}
}

@misc{AgisoftMetashape,
  title        = {Agisoft Metashape: Intelligent photogrammetry software},
  howpublished = {\url{https://www.agisoft.com/}},
  note         = {Accessed: 2026‑02‑27},
}

@article{muller2022instant,
  title={Instant neural graphics primitives with a multiresolution hash encoding},
  author={M{\"u}ller, Thomas and Evans, Alex and Schied, Christoph and Keller, Alexander},
  journal={ACM transactions on graphics (TOG)},
  volume={41},
  number={4},
  pages={1--15},
  year={2022},
  publisher={ACM New York, NY, USA}
}

@article{brydon2023planetary,
  title={Planetary topography measurement by descent stereophotogrammetry},
  author={Brydon, G. and Persaud, D.M. and Jones, G.H.},
  journal={Mullard Space Science Laboratory, University College London},
  year={2023},
  note={The Centre for Planetary Sciences at UCL/Birkbeck, London, UK}
}

@article{blei2017variational,
  author  = {Blei, David M. and Kucukelbir, Alp and McAuliffe, Jon D.},
  title   = {Variational Inference: A Review for Statisticians},
  journal = {Journal of the American Statistical Association},
  volume  = {112},
  number  = {518},
  pages   = {859--877},
  year    = {2017},
  doi     = {10.1080/01621459.2017.1285773}
}

@inproceedings{rezende2015variational,
  author    = {Rezende, Danilo and Mohamed, Shakir},
  title     = {Variational Inference with Normalizing Flows},
  booktitle = {Proceedings of the 32nd International Conference on Machine Learning},
  series    = {Proceedings of Machine Learning Research},
  volume    = {37},
  pages     = {1530--1538},
  year      = {2015},
  publisher = {PMLR}
}

@inproceedings{dolatabadi2020linear,
  author    = {Dolatabadi, Hadi Mohaghegh and Erfani, Sarah
               and Leckie, Christopher},
  title     = {Invertible Generative Modeling Using Linear Rational Splines},
  booktitle = {Proceedings of the Twenty Third International Conference
               on Artificial Intelligence and Statistics},
  series    = {Proceedings of Machine Learning Research},
  volume    = {108},
  pages     = {4236--4246},
  year      = {2020},
  publisher = {PMLR}
}

@article{tomasko2005huygens,
  author  = {Tomasko, M. G. and Archinal, B. and Becker, T. and others},
  title   = {Rain, winds and haze during the {Huygens} probe's descent to {Titan}'s surface},
  journal = {Nature},
  volume  = {438},
  number  = {7069},
  pages   = {765--778},
  year    = {2005},
  doi     = {10.1038/nature04126}
}


\acknowledgements 
Generative artificial intelligence tools were used to assist with some language editing and code development. All scientific ideas, decisions, result verification, and responsibility for the final manuscript remain with the authors.

\thebiography
\begin{biographywithpic}
{Melonie de Almeida}{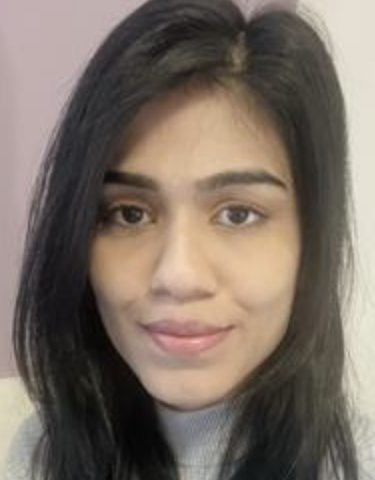}
Melonie de Almeida is a Ph.D. researcher in Computer Science at the University of Glasgow. Her research interests include computer vision, probabilistic modelling, and physics-inspired machine learning, particularly for 3D and 4D reconstruction from limited observations. Her work explores probabilistic approaches that incorporate physical priors for scene reconstruction, with an emphasis on recovering geometry and dynamics from sparse visual information. 
\end{biographywithpic}

\begin{biographywithpic}
{George Brydon}{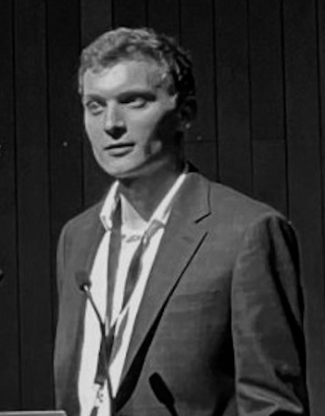}
George Brydon is a researcher and engineer focused on the development of new spaceborne imaging techniques, having gained a Ph.D. in planetary imaging instrumentation from University College London (UCL) in 2021. With experience in both academia and industry, he has contributed to a range of projects from ESA’s Comet Interceptor, to Astroscale’s space debris removal missions. His camera development work incorporates image simulation, and he is the developer of the SIMply image simulation tool
\end{biographywithpic}

\begin{biographywithpic}
{Divya Persaud}{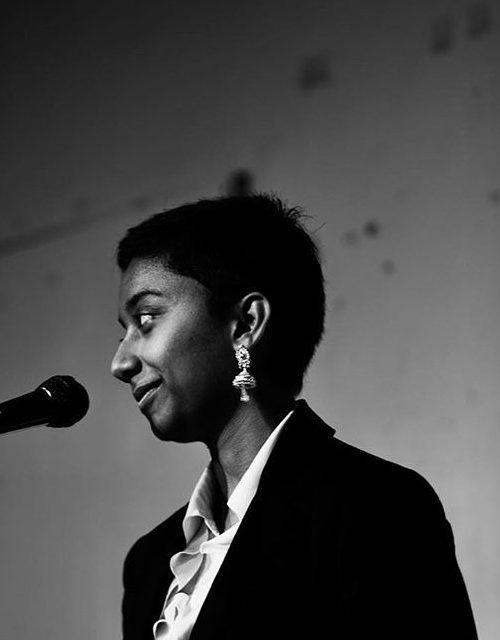}
Divya M. Persaud is a planetary geologist and geospatial scientist. She received her Bachelor of Arts in geology from University of Rochester in 2017 and completed her Ph.D. in Mars imaging at University College London in 2022. As a research fellow at University of Glasgow, her research interests lie in advancing image processing and visualization techniques to support next-generation planetary surface science and mission operations. In her role as research manager for Palestine Space Institute, she also works on analyzing the political economy of the space industry and its geopolitical contexts
\end{biographywithpic}

\begin{biographywithpic}
{John Williamson}{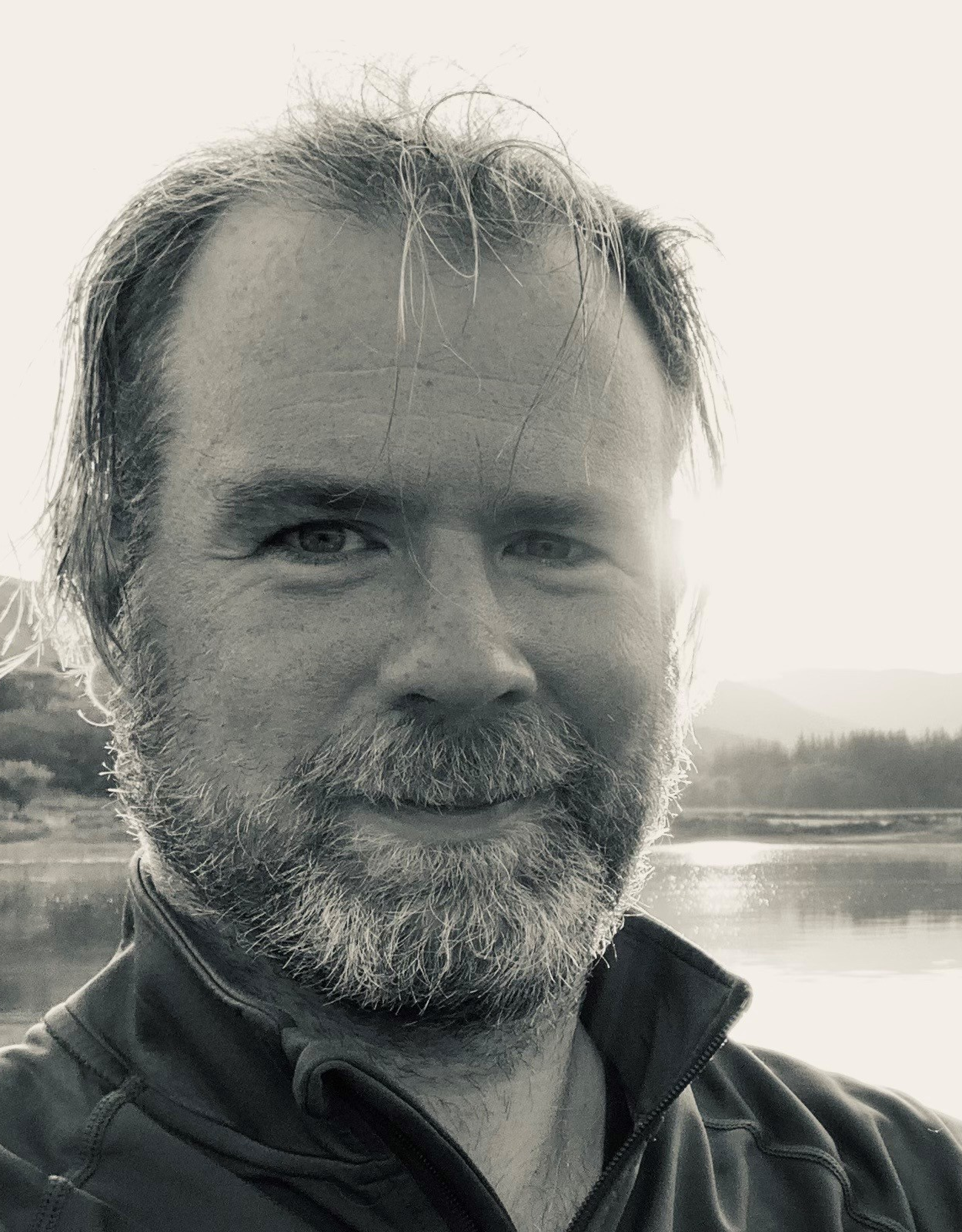}
John H. Williamson is a Senior Lecturer at the University of Glasgow. His research interests are around applications of active inference in interactive systems, machine learning for novel sensing devices, probabilistic modelling and filtering for interaction, and the use Bayesian methods more generally in HCI. In the past he has worked on brain-computer interfaces, mobile interaction and real-time sonification.
\end{biographywithpic}

\begin{biographywithpic}
{Paul Henderson}{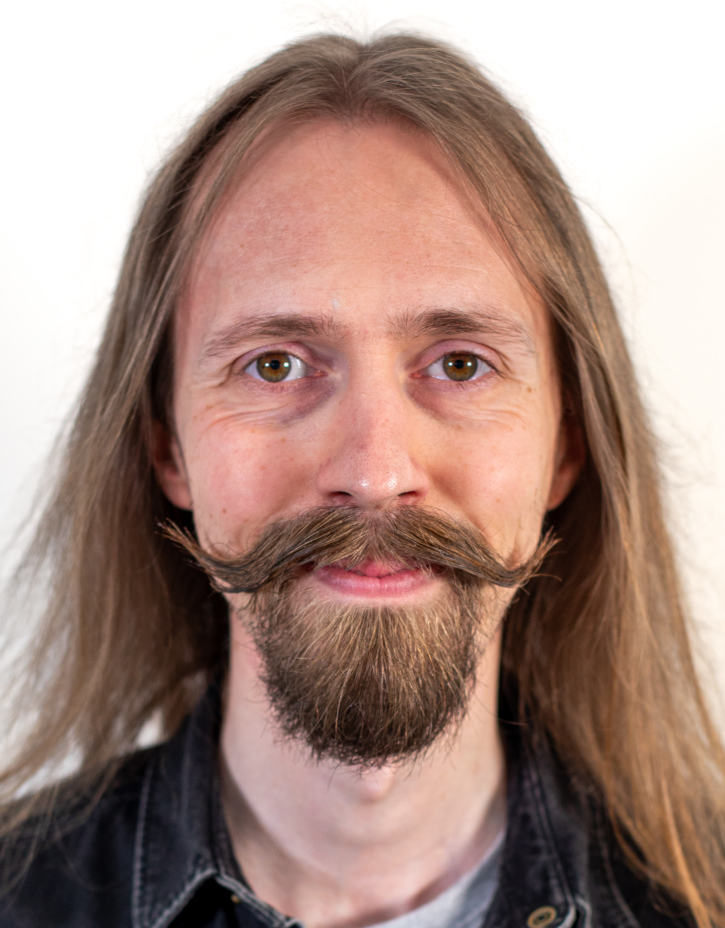}
Paul Henderson received a BA in Mathematics from the University of Cambridge in 2009, MSc in Artificial Intelligence from the University of Edinburgh in 2010, and PhD in Informatics from the University of Edinburgh in 2018. He is now a Senior Lecturer (Associate Professor) at the University of Glasgow, where he specializes in 3D computer vision, probabilistic machine learning, and generative AI for visual data, including applications in the physical sciences and healthcare.
\end{biographywithpic}

\end{document}